\documentclass[letterpaper]{article} 
\usepackage{aaai2027}  
\usepackage[hyphens]{url}  
\usepackage{graphicx} 
\usepackage{natbib}  
\usepackage{caption} 
\usepackage{tabularx}
\usepackage{array}
\usepackage{booktabs}
\usepackage{multirow}
\usepackage{makecell}

\usepackage{amsmath}
\usepackage{amssymb}
\usepackage{amsthm}
\usepackage{algorithm}
\usepackage{algorithmic}
\usepackage{pifont}
\newcommand{\cmark}{\ding{51}}
\newcommand{\xmark}{\ding{55}}

\title{WETAP: Width--Entropy-Aware Token Tree with Probability--Depth Pruning for LLM Speculative Decoding}
\author{
    Leiquan Zheng, Yuan Liu\corresponding
}
\affiliations{
   School of Electronic and Information Engineering, South China University of Technology\\
   eezhengleiquan@mail.scut.edu.cn, eeyliu@scut.edu.cn
}

\begin{document}

\maketitle

\begin{abstract}
Speculative decoding (SD) accelerates LLM inference by using a draft model to generate candidate tokens and a target model to verify them in parallel. Tree-based SD methods further expand candidate sequences into a token tree to increase accepted tokens per verification. We find that the desired expansion width varies with layer-wise uncertainty, adjacent-layer entropy exhibits strong persistence, and deeper tokens can retain acceptance potential even as cumulative draft probability decreases with depth. These findings are not jointly captured by the fixed-width construction and probability-only pruning commonly used in existing methods. Motivated by these findings, we propose WETAP, a training-free framework for adaptive tree construction and pruning. WETAP uses previous-layer entropy to determine the next-layer width and a probability-depth joint score to retain potentially acceptable deep tokens during pruning. Across model families and tasks, WETAP consistently outperforms strong tree-based baselines, achieving up to 2.5$\times$ and 4.8$\times$ speedup on 8B and 70B LLaMA target models, respectively. Integrating WETAP with EAGLE-3 also yields consistent gains, demonstrating compatibility with an EAGLE-style drafter.
\end{abstract}


\section{Introduction}

Large Language Models (LLMs), such as GPT, DeepSeek, and LLaMA \citep{OPENAI2023, liu2024deepseek, touvron2023llama}, have demonstrated strong performance across a wide range of tasks. However, their large parameter sizes and autoregressive decoding incur substantial inference costs, limiting efficient deployment \citep{grattafiori2024llama}.

Speculative decoding (SD) \citep{Stern2018BlockwisePD, xia2022speculative, leviathan2023fast} accelerates LLM inference by using a lightweight draft model to
generate candidate tokens and a target model to verify them in parallel. Under comparable overhead, accepting more tokens per verification generally translates into higher speedup. Tree-based SD methods therefore expand multiple candidate sequences into a draft token tree to improve candidate-token coverage and increase the accepted length \citep{miao2024specinfer, lu2024improving}.

Existing tree-based methods typically construct token trees through layer-by-layer expansion, where the number of retained tokens in each layer is predefined or fixed
\citep{miao2024specinfer, lu2024improving}. When the constructed tree exceeds the predefined token budget, it is pruned based on cumulative draft probability along each token's generation path \citep{wang2025opt, svirschevski2024specexec}. Although the final tree may exhibit an adaptive shape, this adaptivity mainly arises during pruning, while the layer-wise width allocation during construction remains predetermined and non-adaptive. In addition, because cumulative draft probability decreases with tree depth, probability-only pruning favors shallow tokens and may discard deep tokens that still retain acceptance potential.

Through empirical analysis, we identify three key findings. First, the desired expansion width varies with layer-wise uncertainty: high-entropy layers benefit from broader exploration, whereas low-entropy layers require fewer candidate tokens. Second, adjacent layers exhibit strong entropy persistence, suggesting that the entropy of the previous layer can serve as a useful signal for the next-layer uncertainty. Third, although cumulative draft probability decreases with tree depth, deeper tokens with low cumulative probabilities can still retain acceptance potential, which probability-only pruning may discard.

Motivated by these findings, we propose WETAP, a training-free framework for adaptive token tree construction and pruning. During construction, WETAP uses the entropy of the previous layer to determine the next-layer expansion width, allocating more tokens to uncertain layers and fewer to confident ones. During pruning, it
combines cumulative draft probability with token depth to retain potentially acceptable deep tokens under a fixed token budget. A pruning-and-repair procedure further guarantees the structural validity of the final tree.

Our main contributions are summarized as follows: 
\begin{itemize}
    \item We identify three empirical findings for tree-based SD methods: (i) expansion-width demand varies with layer-wise uncertainty, (ii) adjacent-layer entropy exhibits strong persistence, and (iii) deeper tokens can retain acceptance potential even with lower cumulative draft probabilities.

    \item Based on the insights above, we propose WETAP, a training-free framework that adaptively constructs the token tree with entropy-guided expansion width and performs probability-depth joint pruning to retain more potentially acceptable deep-layer tokens.

    \item Extensive experiments across tasks and model families demonstrate WETAP's consistent speedup improvements over strong tree-based baselines. Integrating WETAP with EAGLE-3 also yields consistent gains.
\end{itemize}

\section{Related Work}

\paragraph{Variants of speculative decoding.} Speculative decoding has been extended in various directions to improve efficiency and acceptance performance. Some methods replace the conventional draft model with lightweight modules~\citep{Li2024EAGLE2FI, li2024eagle, li2026eagle, cai2024medusa, cheng2024recurrent}, while others exploit self-speculation or early-exit mechanisms~\citep{liu2024kangaroo, xia2025swift, elhoushi2024layerskip, zheng2026leapzoneawaremctsllm}. For example, EAGLE-style methods~\citep{Li2024EAGLE2FI, li2024eagle, li2026eagle} draft at the feature level with a lightweight module, and subsequent studies improve its training strategy or architecture through on-policy learning and cross-attention designs~\citep{zhang2024learning, Zimmer2024MixtureOA}. 

More recently, parallel multi-token drafting has emerged as an alternative to autoregressive drafting, including P-EAGLE~\citep{hui2026p}, block-diffusion DFlash~\citep{chen2026dflash}, and hybrid DSpark~\citep{cheng2026dspark}.

\paragraph{Tree-based drafting.} Tree-based methods extend draft generation from a single sequence to multiple candidate sequences organized as a token tree. Many methods adopt manually specified tree shapes~\citep{cai2024medusa, luo2024turning} or fixed-width tree construction~\citep{miao2024specinfer, lu2024improving, qin2025optimized}; notably, DSBD~\citep{qin2025dynamic} dynamically adapts beam width during verification while still building a fixed-width draft tree. To construct the tree more adaptively, Sequoia~\citep{chen2024sequoia} optimizes tree structures via dynamic programming, while EAGLE-2~\citep{Li2024EAGLE2FI}, SpecExec~\citep{svirschevski2024specexec}, and OPT-Tree~\citep{wang2025opt} first construct a larger tree and subsequently prune it to a predefined token budget primarily based on cumulative draft probability.

More recently, TALON~\citep{liu2026talon} introduces budget-driven adaptive tree construction, using confidence-gated expansion to dynamically balance tree width and depth under a predefined token budget. It directly constructs the final tree within the token budget, eliminating the need for pruning after construction.

Despite these advances, existing tree-based methods typically address either adaptive construction or budget pruning in isolation. Fixed-width construction does not adapt candidate allocation to layer-wise uncertainty, while probability-only pruning favors shallow tokens as cumulative draft probability decreases with depth. TALON addresses construction adaptivity through online width--depth allocation, but does not explicitly account for the acceptance potential of deeper tokens with lower cumulative draft probabilities.

In contrast, WETAP jointly improves tree construction and pruning within a unified training-free framework. It leverages adjacent-layer entropy persistence to adapt next-layer expansion width and applies a probability--depth joint score during pruning, thereby accounting for layer-wise uncertainty and preserving promising deeper tokens with lower cumulative probabilities. A detailed comparison with related tree-based methods is provided in Appendix C.

\section{Empirical Observations}\label{sec:empiri}
This section presents three empirical observations and summarizes their key insights, which motivate the design of WETAP. We further verify their generality across datasets in Appendix D.1.

\subsection{Entropy-Dependent Expansion Width Demand} \label{subsec:3.1}

\begin{figure}[t]
  \centering
  \includegraphics[width=\columnwidth]{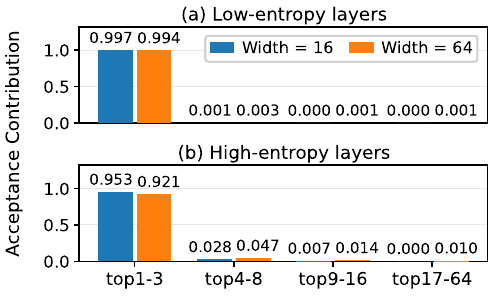}
  \caption{Acceptance contribution of different intervals in low-entropy and high-entropy layers with different widths.}
  \label{fig:entropy_motivation}
\end{figure}

To analyze the relationship between layer-wise entropy and expansion width, we categorize layers into low- and high-entropy states with a threshold of 0.5, which only groups layers for analysis. For each entropy state and width setting, we measure the total acceptance contribution of tokens in different probability-rank intervals. As shown in Figure~\ref{fig:entropy_motivation}(a), low-entropy layers exhibit highly concentrated acceptance: across widths, the top-3 tokens maintain acceptance contribution around 0.99, while lower-ranked tokens contribute negligibly. 

In contrast, high-entropy layers exhibit a less concentrated acceptance distribution, as shown in Figure~\ref{fig:entropy_motivation}(b). Since verification proceeds from top-ranked tokens to lower ones and moves to the next layer once one token is accepted, acceptance is naturally biased toward top-ranked tokens. However, increasing the width from 16 to 64 nearly doubles the contribution of non-top-3 tokens from 0.035 to 0.071, indicating more dispersed acceptance potential in high-entropy layers.

\noindent\textbf{Key Insight I:} The effective expansion width is highly related to layer-wise entropy. Low-entropy layers usually require a smaller width, while high-entropy layers benefit from a larger width. Therefore, a fixed width is suboptimal across layers.

\subsection{Adjacent-Layer Entropy Persistence}\label{subsec:3.2}

Section~\ref{subsec:3.1} shows that different entropy states require different expansion widths. However, in practical tree construction, the width of layer $t+1$ must be determined before this layer is fully expanded, so its own entropy cannot be computed beforehand. To examine whether the entropy of layer $t$ is predictive of the uncertainty of layer $t+1$, we use the same entropy categorization as in Section~\ref{subsec:3.1} and compute entropy-state transition probabilities across adjacent layers on MT-Bench.

As shown in Table~\ref{tab:entropy_transition}, entropy states exhibit strong persistence across adjacent layers: a low-entropy layer is followed by another low-entropy layer with a probability of 87.9\%, while a high-entropy layer is followed by another high-entropy layer with a probability of 97.9\%. 

\noindent\textbf{Key Insight II:} Adjacent layers tend to remain in the same entropy state, indicating clear adjacent-layer entropy persistence. Therefore, the entropy of layer $t$ can serve as an informative signal for estimating the uncertainty of layer $t+1$.

\begin{table}[t]
\centering
\small
\setlength{\tabcolsep}{4pt}
\renewcommand{\arraystretch}{1.02}
\begin{tabular}{@{}lcc@{}}
\hline
Layer $t$ State
& Layer $t\!+\!1$ Low 
& Layer $t\!+\!1$ High\\
\hline
\textbf{Low Entropy}  & \textbf{87.9\%} & 12.1\% \\
\textbf{High Entropy} & 2.1\% & \textbf{97.9\%} \\
\hline
\end{tabular}
\caption{Transition probabilities of layer-wise entropy states from layer $t$ to layer $t+1$.}
\label{tab:entropy_transition}
\end{table}

\begin{figure}[t]
  \centering
  \includegraphics[width=\columnwidth]{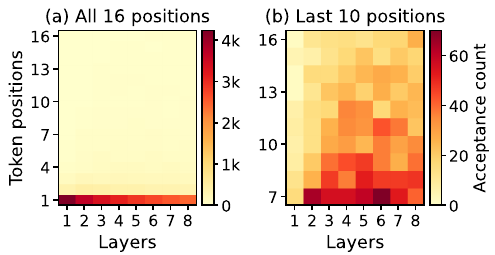}
  \caption{Heatmaps of acceptance counts across 8 layers. Smaller position indices denote higher-ranked tokens and are shown lower on the y-axis. (a) shows all 16 positions, and (b) shows the last 10 lower-ranked positions.}
  \label{fig:heatmap}
\end{figure}

\subsection{Acceptance Potential of Deep Low-Probability Tokens}\label{subsec:3.3}

To analyze token acceptance across positions and layers, we construct a draft token tree with depth $8$ and fixed width $16$. Within each layer, tokens are ranked by cumulative draft probability: higher-ranked tokens have smaller position indices and are shown lower on the heatmap y-axis in Figure~\ref{fig:heatmap}.

Figure~\ref{fig:heatmap}(a) shows that acceptance counts decrease with tree depth, which naturally reflects both reduced path reachability and conditional acceptance at deeper layers. Meanwhile, Figure~\ref{fig:heatmap}(b) focuses on the last ten lower-ranked positions, where tokens have relatively low cumulative draft probabilities. Within these positions, acceptance counts are generally higher in deeper layers, showing that deeper tokens can still retain non-negligible acceptance potential despite their lower cumulative probabilities. Consequently, as cumulative probability decreases with depth, ranking solely by cumulative probability favors shallow tokens and may discard promising deeper ones.

\noindent\textbf{Key Insight III:} Although cumulative draft probability decreases with depth, low-probability tokens in deeper layers can still retain non-negligible acceptance potential.

\begin{figure*}[t]
    \centering
    \includegraphics[width=0.80\textwidth]{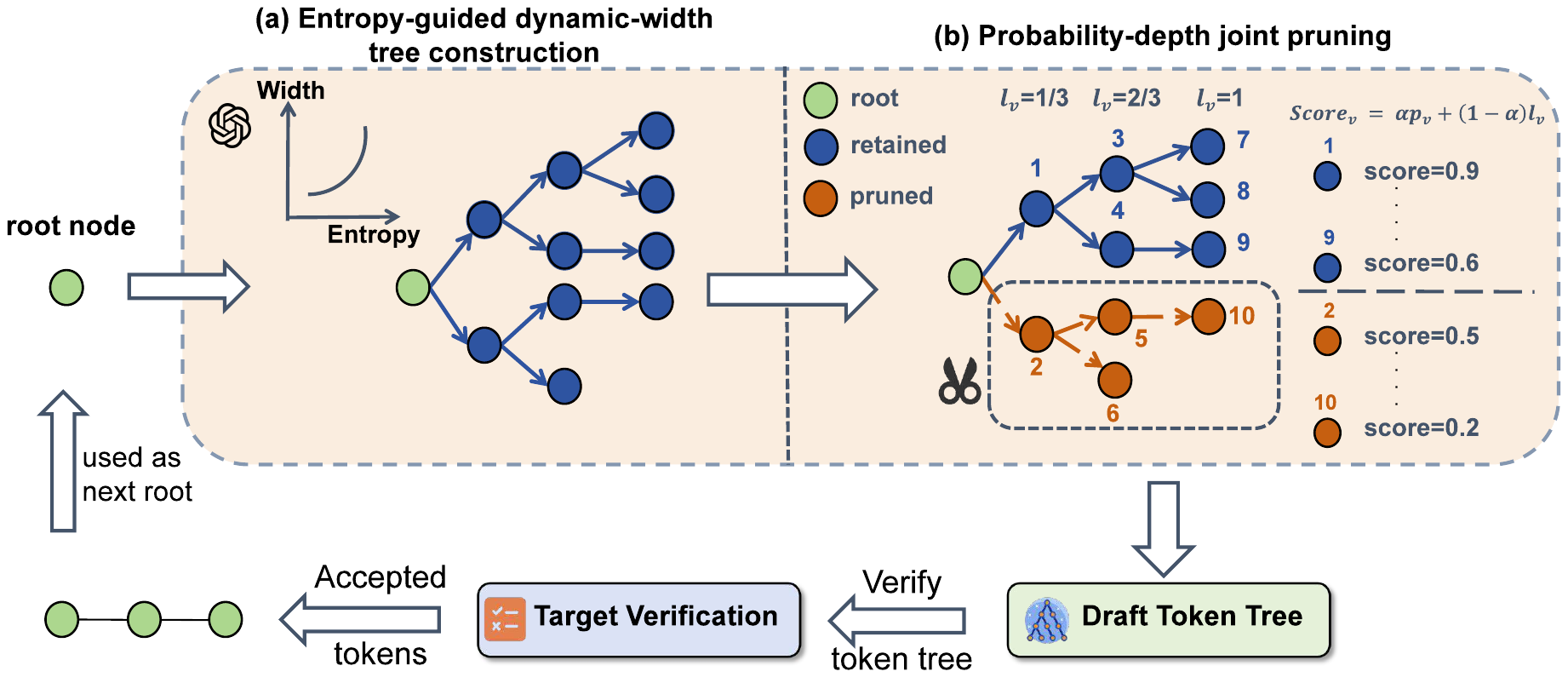}
    \caption{
    Illustration of one SD iteration in WETAP. (a) Entropy-guided dynamic-width tree construction, where the width of each layer is determined according to the entropy of the previous layer. (b) Probability-depth joint pruning, which prunes the token tree to the predefined budget by jointly considering token probability and depth. The pruned draft token tree is then verified by the target model and accepted tokens are appended to the input prefix for the next iteration.
    }
    \label{fig:illustration}
\end{figure*}

\section{Methodology}\label{sec:wetap}

Based on the insights above, we propose WETAP, a training-free SD framework that adaptively constructs and prunes the draft token tree.

As illustrated in Figure~\ref{fig:illustration}, each SD iteration consists of two key stages. First, WETAP constructs a draft token tree adaptively with entropy-guided dynamic width (§~\ref{subsec:4.1}). Second, the token tree is pruned by the probability-depth joint score (§~\ref{subsec:4.2}). The algorithms are detailed in Appendix A.

\subsection{Entropy-Guided Dynamic-Width Construction} \label{subsec:4.1}

In existing tree-based SD methods, token tree construction aims to generate candidate tokens with high acceptance potential. Since draft probabilities are commonly used as a proxy for target probabilities, the objective of tree construction is typically formulated as maximizing the sum of cumulative draft probabilities within the token tree:
\begin{equation}
	\max_{\mathcal{T}} \sum_{v \in \mathcal{T}} f(v),
\end{equation}
where $f(v)$ denotes the cumulative draft probability of token $v$ along its generation path:
\begin{equation}
    f(v) = \prod_{\hat{v} \in \mathrm{Anc}(v)} p_d(\hat{v}),
\end{equation}
where $\mathrm{Anc}(v)$ denotes all tokens along the root-to-$v$ path (including $v$), and $p_d(\mathrm{root})=1$. Existing tree construction methods generally prioritize tokens with higher cumulative draft probabilities during expansion. WETAP also keeps this probability-based token ranking, but dynamically adjusts how many tokens should be allocated in each layer.

As revealed in Section~\ref{subsec:3.1}, the desired expansion width is closely related to layer-wise entropy. Applying a fixed width to each layer therefore fails to adapt to layer-wise uncertainty, causing under-exploration in high-uncertainty layers and unnecessary drafting cost in low-uncertainty layers. To address this issue, WETAP replaces the fixed-width design with entropy-guided dynamic-width construction, where higher-entropy layers are assigned larger expansion widths, while lower-entropy layers use smaller widths. This motivates modeling the expansion width as a monotonic function of layer-wise entropy, which can be motivated by the following proposition.

\noindent\textbf{Proposition 1.}
Under an exponential approximation of token probabilities and a simplified coverage-cost objective, the optimal expansion width $W_t^*$ increases monotonically with layer entropy:
\begin{equation}
    \frac{\partial W_t^*}{\partial H_t}>0.
\end{equation}
The proof is provided in Appendix F, modeling width selection as a trade-off between expansion cost and candidate coverage.

However, determining the optimal width for layer $t+1$ requires its corresponding entropy, which is unavailable prior to its expansion. Leveraging the entropy persistence across adjacent layers observed in Section~\ref{subsec:3.2}, WETAP uses the entropy of layer $t$ as a proxy for estimating the uncertainty of layer $t+1$ and determines the expansion width $W_{t+1}$ through a predefined monotonic mapping from $H_t$.

Specifically, to balance the exploration space and computation overhead, we bound the expansion width within a predefined feasible range $[W_{\min}, W_{\max}]$. Then, to compute entropy $H_t$, cumulative draft probabilities within layer $t$ are first $\ell_1$-normalized to form a valid probability distribution:
\begin{equation}
	p^{\prime}(x_i) = \frac{p(x_i)}{\sum_{j=1}^{W_t} p(x_j)}.
\end{equation}
The layer-wise entropy is then computed as
\begin{equation}
	H_t = - \sum_{i=1}^{W_t} p^{\prime}(x_i) \log p^{\prime}(x_i).
\end{equation}
Since the absolute entropy value scales with the number of tokens $W_t$, we normalize it against its theoretical maximum $\log W_t$ to obtain a relative value $H_t^{\mathrm{norm}}$:
\begin{equation}
	H^{\mathrm{norm}}_t = \min\!\left(1, \max\!\left(0, \frac{H_t}{\log W_t}\right)\right).
\end{equation}
Finally, WETAP determines the expansion width of the next layer through a continuous mapping:
\begin{equation}
    W_{t+1} = \mathrm{round}(W_{\min} + (W_{\max} - W_{\min})(H_t^{\mathrm{norm}})^{\gamma}),
\end{equation}
where $\gamma > 0$ and the first layer is initialized as $W_1 = W_{\min}$.

After determining $W_{t+1}$, all tokens in layer $t$ are forwarded in parallel by the draft model to obtain their next-token distributions. WETAP then multinomially samples and retains $W_{t+1}$ tokens from these distributions according to their cumulative draft probabilities. Thus, the number of child tokens from each parent token is dynamically determined.

In this way, the expansion width scales with layer-wise uncertainty: it is set to $W_{\min}$ when the distribution is fully concentrated ($H^{\mathrm{norm}}_{t}=0$), and reaches $W_{\max}$ when the distribution is maximally dispersed ($H^{\mathrm{norm}}_{t}=1$). This enables WETAP to expand more draft tokens in uncertain layers and fewer in confident ones.

\subsection{Probability-Depth Joint Pruning}\label{subsec:4.2}

After entropy-guided dynamic-width construction, the token tree may exceed the predefined token budget and thus requires pruning. Probability-only pruning tends to favor shallow and high-probability tokens because cumulative probabilities decrease along generation paths. However, as shown in Section~\ref{subsec:3.3}, some deeper tokens with low cumulative probabilities can still retain non-negligible acceptance potential. As a result, probability-only pruning may discard these potential deep-layer tokens, revealing the insufficiency of probability alone for tree pruning.

Motivated by this observation, WETAP performs probability-depth joint pruning, which incorporates token depth as an additional pruning factor. For a token $v$ at depth $d_v$, we normalize its depth as $l_v = d_v / D$, where $D$ denotes the maximum tree depth. To combine depth with cumulative probability on a comparable scale, we min--max normalize the cumulative draft probability $p_v$ of each token:
\begin{equation}
    \tilde{p}_v =
    \frac{p_v - p_{\min}}{p_{\max} - p_{\min} + \epsilon},
\end{equation}
where $p_{\min}$ and $p_{\max}$ are computed over all tokens in the tree, and $\epsilon$ is a small constant for numerical stability. The pruning score of each token $v$ is then defined as a weighted sum of its normalized cumulative probability and normalized depth:
\begin{equation}\label{eq:joint_score}
    \mathrm{Score}_v = \alpha \, \tilde{p}_v + (1-\alpha) \, l_v,
\end{equation}
where $\alpha \in [0, 1]$ controls the trade-off between cumulative probability and depth. The depth term favors deeper tokens that may retain non-negligible acceptance potential despite relatively lower cumulative probabilities.

We further provide a sufficient-condition analysis to motivate incorporating depth into pruning.

\noindent\textbf{Proposition 2.}
Under a fixed draft-token budget, let $\mathcal{V}_{\mathrm{prob}}$ denote the token set retained by probability-only pruning. Let $\mathcal{V}_{\mathrm{joint}}$ denote the token set obtained by replacing a subset of shallow tokens from $\mathcal{V}_{\mathrm{prob}}$, denoted as $\mathcal{U}_{\mathrm{shallow}} \subset \mathcal{V}_{\mathrm{prob}}$, with deeper tokens $\mathcal{W}_{\mathrm{deep}}$, where $|\mathcal{U}_{\mathrm{shallow}}|=|\mathcal{W}_{\mathrm{deep}}|$. If
\begin{equation}
    \sum_{w \in \mathcal{W}_{\mathrm{deep}}} \mathrm{P}(A_w)
    >
    \sum_{u \in \mathcal{U}_{\mathrm{shallow}}} \mathrm{P}(A_u),
\end{equation}
then this replacement yields a higher expected accepted length:
\begin{equation}
    \mathrm{E}[L]_{\mathcal{V}_{\mathrm{joint}}}
    -
    \mathrm{E}[L]_{\mathcal{V}_{\mathrm{prob}}}
    >
    0.
\end{equation}

The proof of Proposition 2 is provided in Appendix G. This proposition provides a sufficient condition under which reallocating budget from shallow to deeper tokens improves the expected accepted length; it motivates Equation~(\ref{eq:joint_score}) as an empirically effective heuristic.

However, directly selecting tokens by this joint score may break the tree structure. Unlike probability-only pruning, where a child always has a lower cumulative probability than its ancestors, the depth term in Equation~(\ref{eq:joint_score}) may rank a child above its parent, discarding required ancestors and producing an invalid token tree.

To address this issue, WETAP applies a four-stage pruning-and-repair procedure illustrated in Appendix E: (S1) score-based pruning selects the top-$B$ tokens by the probability--depth joint score; (S2) structure completion supplements all omitted ancestors of selected tokens to ensure a valid tree, which may temporarily exceed $B$; (S3) shallow-leaf refinement removes shallow leaf tokens first, as they offer shorter continuation paths; and (S4) fallback pruning iteratively discards remaining leaf tokens with the lowest cumulative probabilities until the token budget $B$ is met.

Finally, the pruned draft tree is verified in parallel by the target model via standard lossless speculative sampling~\citep{leviathan2023fast}: each token $x$ with target and draft probabilities $p(x)$ and $q(x)$ is accepted with probability $\min(1, p(x)/q(x))$, with residual resampling upon the first rejected token. Then accepted tokens and one bonus token form the next prefix, preserving the target distribution.

\section{Experiments}

\begin{table*}[t]
\centering
\small
\setlength{\tabcolsep}{3pt}

\begin{tabularx}{\textwidth}{@{}l l *{7}{>{\centering\arraybackslash}X}@{}}
\toprule

\multirow{2}{*}{\textbf{Target Model}} &
\multirow{2}{*}{\textbf{Method}} &
\multicolumn{2}{c}{\textbf{MT-Bench}} &
\multicolumn{2}{c}{\textbf{HumanEval}} &
\multicolumn{2}{c}{\textbf{GSM8K}} &
\multirow{2}{*}{\makecell{\textbf{Overall}\\\textbf{Speedup}}} \\

\cmidrule(lr){3-4}
\cmidrule(lr){5-6}
\cmidrule(lr){7-8}

& & $M$ & Speedup & $M$ & Speedup & $M$ & Speedup & \\

\midrule

\multicolumn{9}{c}{\textbf{Temperature = 0}} \\

\midrule

\multirow{7}{*}{\textbf{LLaMA-3.1-8B-Instruct}}

& Vanilla             
& 1.00 & 1.00$\times$
& 1.00 & 1.00$\times$
& 1.00 & 1.00$\times$
& 1.00$\times$ \\

& \textsc{SpecInfer}
& 6.61 & 2.16$\times$
& 5.60 & 1.92$\times$
& 5.47 & 2.05$\times$
& 2.04$\times$ \\

& \textsc{DSBD}
& 3.68 & 1.10$\times$
& 5.11 & 1.57$\times$
& 4.04 & 1.27$\times$
& 1.31$\times$ \\

& \textsc{SpecExec}
& 7.12 & 1.26$\times$
& 7.67 & 1.32$\times$
& 7.73 & 1.32$\times$
& 1.30$\times$ \\

& \textsc{MTAD}
& 7.69 & 2.12$\times$
& 8.42 & 2.23$\times$
& 8.31 & 2.20$\times$
& 2.18$\times$ \\

& \textsc{OPT-Tree}
& 6.17 & 2.18$\times$
& 7.63 & 2.20$\times$
& 7.30 & 2.24$\times$
& 2.21$\times$ \\

& \textbf{WETAP (Ours)}
& 8.01 & \textbf{2.44$\times$}
& 8.65 & \textbf{2.51$\times$}
& 8.58 & \textbf{2.50$\times$}
& \textbf{2.48$\times$} \\

\midrule

\multirow{7}{*}{\textbf{LLaMA-3.1-70B-Instruct}}

& Vanilla
& 1.00 & 1.00$\times$
& 1.00 & 1.00$\times$
& 1.00 & 1.00$\times$
& 1.00$\times$ \\

& \textsc{SpecInfer}
& 3.99 & 1.91$\times$
& 6.37 & 4.04$\times$
& 5.95 & 3.94$\times$
& 3.30$\times$ \\

& \textsc{DSBD}
& 3.39 & 2.14$\times$
& 3.84 & 2.36$\times$
& 3.65 & 2.27$\times$
& 2.26$\times$ \\

& \textsc{SpecExec}
& 6.58 & 2.55$\times$
& 7.41 & 2.71$\times$
& 7.83 & 2.97$\times$
& 2.74$\times$ \\

& \textsc{MTAD}
& 5.69 & 2.22$\times$
& 7.41 & 3.94$\times$
& 7.26 & 3.95$\times$
& 3.37$\times$ \\

& \textsc{OPT-Tree}
& 5.44 & 3.78$\times$
& 6.02 & 3.86$\times$
& 6.27 & 4.13$\times$
& 3.92$\times$ \\

& \textbf{WETAP (Ours)}
& 6.24 & \textbf{3.88$\times$}
& 7.75 & \textbf{4.64$\times$}
& 7.68 & \textbf{4.79$\times$}
& \textbf{4.44$\times$} \\

\midrule

\multicolumn{9}{c}{\textbf{Temperature = 1}} \\

\midrule

\multirow{7}{*}{\textbf{LLaMA-3.1-8B-Instruct}}

& Vanilla
& 1.00 & 1.00$\times$
& 1.00 & 1.00$\times$
& 1.00 & 1.00$\times$
& 1.00$\times$ \\

& \textsc{SpecInfer}
& 6.24 & 1.91$\times$
& 5.35 & 1.74$\times$
& 5.21 & 1.58$\times$
& 1.74$\times$ \\

& \textsc{DSBD}
& 5.49 & 1.51$\times$
& 6.32 & 1.78$\times$
& 6.06 & 1.61$\times$
& 1.63$\times$ \\

& \textsc{SpecExec}
& 5.32 & 0.93$\times$
& 5.57 & 0.95$\times$
& 5.65 & 0.98$\times$
& 0.95$\times$ \\

& \textsc{MTAD}
& 8.06 & 2.02$\times$
& 8.46 & 2.09$\times$
& 8.36 & 2.03$\times$
& 2.05$\times$ \\

& \textsc{OPT-Tree}
& 5.59 & 2.06$\times$
& 7.15 & 2.06$\times$
& 6.49 & 2.08$\times$
& 2.07$\times$ \\

& \textbf{WETAP (Ours)}
& 7.90 & \textbf{2.32$\times$}
& 8.46 & \textbf{2.40$\times$}
& 8.28 & \textbf{2.37$\times$}
& \textbf{2.36$\times$} \\

\midrule

\multirow{7}{*}{\textbf{LLaMA-3.1-70B-Instruct}}

& Vanilla
& 1.00 & 1.00$\times$
& 1.00 & 1.00$\times$
& 1.00 & 1.00$\times$
& 1.00$\times$ \\

& \textsc{SpecInfer}
& 4.29 & 2.91$\times$
& 6.08 & 3.87$\times$
& 5.86 & 3.80$\times$
& 3.53$\times$ \\

& \textsc{DSBD}
& 3.80 & 2.26$\times$
& 5.38 & 3.13$\times$
& 4.69 & 2.71$\times$
& 2.70$\times$ \\

& \textsc{SpecExec}
& 5.28 & 2.01$\times$
& 5.81 & 2.09$\times$
& 5.97 & 2.28$\times$
& 2.13$\times$ \\

& \textsc{MTAD}
& 6.63 & 3.42$\times$
& 7.83 & 3.94$\times$
& 7.62 & 3.93$\times$
& 3.76$\times$ \\

& \textsc{OPT-Tree}
& 5.05 & 3.65$\times$
& 6.69 & 4.15$\times$
& 6.64 & 4.32$\times$
& 4.04$\times$ \\

& \textbf{WETAP (Ours)}
& 6.42 & \textbf{3.85$\times$}
& 7.65 & \textbf{4.55$\times$}
& 7.58 & \textbf{4.59$\times$}
& \textbf{4.33$\times$} \\

\bottomrule

\end{tabularx}

\caption{Comparison between WETAP and other training-free tree-based SD methods. We report the mean generation length $M$ and wall-time speedup on different datasets under Temperature = 0 and Temperature = 1.}

\label{tab:main_results}

\end{table*}

\subsection{Experiment Setups}\label{setup}

\paragraph{Datasets and models.} We evaluate WETAP on three text generation tasks: MT-Bench \citep{zheng2023judging}, HumanEval \citep{chen2021evaluating}, and GSM8K \citep{cobbe2021training}, with a maximum generation length of 1024 and a batch size of 1. We use LLaMA-3.2-1B-Instruct as the draft model, and LLaMA-3.1-8B-Instruct and LLaMA-3.1-70B-Instruct as target models. For LLaMA-3.1-8B-Instruct, we use a single NVIDIA L20 GPU with 48GB memory. For LLaMA-3.1-70B-Instruct, we use two NVIDIA A800 GPUs with 80GB memory.

\paragraph{Training-free baselines.} We compare WETAP with training-free tree-based SD methods: SpecInfer \citep{miao2024specinfer}, DSBD \citep{qin2025dynamic}, SpecExec \citep{svirschevski2024specexec}, MTAD \citep{qin2025optimized} and OPT-Tree \citep{wang2025opt}. We focus our comparison on SD methods that also concentrate on token tree construction and pruning. Therefore, methods based on additional training or orthogonal acceleration mechanisms are not included.

\paragraph{Experiment setups.} We set top-$K$ to 10 and top-$P$ to 0.9 for candidate token selection. All experiments are conducted with a fixed random seed of 0. Following common tree-based SD settings, all methods use a shared tree depth of 8 and a draft-token budget of 64 without method-specific tuning. 

For non-pruning methods including SpecInfer, MTAD, and DSBD (using its memory-saving single-path beam variant), we set the layer width to 8, with SpecInfer adopting a fork-like tree structure. For adaptive and pruning-based methods, OPT-Tree uses $n=64$ with max depth 8 and early stopping threshold $\delta=0.5$, and WETAP constructs trees with a layer width range of $[8, 64]$ before pruning. In addition, WETAP uses $\alpha=0.8$ and $\gamma=1.2$ consistently without dataset-specific tuning.

\paragraph{Evaluation metrics.} We report mean generated length $M$ and wall-time speedup over vanilla autoregressive decoding. Since all methods except MTAD use the lossless verification strategy and preserve the target distribution, we focus on generation length and inference speedup rather than generation quality.

\subsection{Main Results}\label{subsec:main}

Table~\ref{tab:main_results} reports the comparison between WETAP and other tree-based methods across multiple datasets, models, and sampling temperatures.

Across all scenarios, WETAP consistently achieves the highest overall speedup among the compared methods. Under Temperature = 0, WETAP achieves $2.48\times$ and $4.44\times$ speedup on LLaMA-3.1-8B-Instruct and LLaMA-3.1-70B-Instruct, respectively. When Temperature = 1, WETAP still maintains clear advantages, achieving $2.36\times$ and $4.33\times$ speedup on the two target models. These improvements demonstrate the effectiveness of adaptive tree construction and pruning in WETAP. Moreover, WETAP maintains consistent acceleration with larger target models, demonstrating that the proposed adaptive construction and pruning strategies remain effective.

\subsection{Ablation Study}

\begin{table}[t]
\centering
\small
\setlength{\tabcolsep}{3pt}
\renewcommand{\arraystretch}{1.05}
\begin{tabular}{@{}lcccc@{}}
\toprule
\textbf{Method} &
\makecell{\textbf{MT-}\\\textbf{Bench}} &
\makecell{\textbf{Human}\\\textbf{Eval}} &
\textbf{GSM8K} &
\makecell{\textbf{Overall}\\\textbf{Speedup}} \\
\midrule
\textbf{WETAP}
& \textbf{2.44$\times$}
& \textbf{2.51$\times$}
& \textbf{2.50$\times$}
& \textbf{2.48$\times$} \\
\quad \textit{w/o DW}
& 2.21$\times$
& 2.30$\times$
& 2.26$\times$
& 2.26$\times$ \\
\quad \textit{w/o PDJP}
& 2.18$\times$
& 2.24$\times$
& 2.19$\times$
& 2.20$\times$ \\
\quad \textit{Width $[8,32]$}
& 2.30$\times$
& 2.41$\times$
& 2.42$\times$
& 2.38$\times$ \\
\quad \textit{Width $[16,64]$}
& 2.34$\times$
& 2.35$\times$
& 2.40$\times$
& 2.36$\times$ \\
\bottomrule
\end{tabular}
\caption{Ablation study of WETAP components and width ranges. \textit{w/o DW} uses fixed width 32, and \textit{w/o PDJP} uses probability-only pruning.}
\label{tab:ablation}
\end{table}

We conduct an ablation study to examine the contribution of key components in WETAP and its sensitivity to the expansion width range. Table~\ref{tab:ablation} reports the results after removing dynamic width (\textit{w/o DW}), removing probability--depth joint pruning (\textit{w/o PDJP}), and varying $[W_{\min}, W_{\max}]$.

Replacing entropy-guided dynamic width with fixed width 32 reduces the overall speedup from $2.48\times$ to $2.26\times$, showing that entropy-guided dynamic width helps construct more effective token trees by adapting tree construction to layer-wise uncertainty.

Replacing probability-depth pruning with probability-only pruning decreases the overall speedup to $2.20\times$. This demonstrates that incorporating depth information helps retain potentially acceptable deeper tokens and improves the effectiveness of pruning.

For width-range sensitivity, changing the default $[8, 64]$ to $[8, 32]$ or $[16, 64]$ causes only modest variation, while all ranges still outperform fixed-width construction across widths 16--128 as shown in Appendix D.3.

Together, these results demonstrate that both components contribute notable benefits and that WETAP remains robust across different width ranges.

\subsection{Further Analysis}

\paragraph{Compatibility with EAGLE-3.}
To verify the compatibility of WETAP with advanced draft models, we integrate WETAP with EAGLE-3 and compare it with the original EAGLE-3 tree construction strategy on LLaMA-3.1-8B-Instruct when Temperature = 0. WETAP dynamically adjusts the expansion width within $[8,16]$. For fair comparison, the original EAGLE-3 uses a fixed expansion width of 16.

As shown in Table~\ref{tab:eagle3}, WETAP consistently improves EAGLE-3 across all tasks, increasing the overall speedup from $3.49\times$ to $3.78\times$. Since EAGLE-3 improves draft-target alignment through training while WETAP optimizes token tree construction and pruning, the two approaches are complementary. WETAP further improves the quality of the token tree by entropy-guided width allocation and probability-depth joint pruning without additional training.

\begin{table}[t]
\centering
\small
\setlength{\tabcolsep}{4pt}
\renewcommand{\arraystretch}{1.05}
\begin{tabular}{@{}lcccc@{}}
\toprule
\textbf{Method} &
\textbf{MT-Bench} &
\textbf{HumanEval} &
\textbf{GSM8K} &
\makecell{\textbf{Overall}\\\textbf{Speedup}} \\
\midrule
EAGLE-3
& 3.23$\times$
& 3.89$\times$
& 3.35$\times$
& 3.49$\times$ \\

\quad \textit{+ WETAP}
& \textbf{3.49$\times$}
& \textbf{4.17$\times$}
& \textbf{3.69$\times$}
& \textbf{3.78$\times$} \\
\bottomrule
\end{tabular}
\caption{Compatibility evaluation of WETAP with EAGLE-3.}
\label{tab:eagle3}
\end{table}

\begin{table}[t]
\centering
\small
\setlength{\tabcolsep}{3pt}
\renewcommand{\arraystretch}{1.05}
\begin{tabular}{@{}lcccc@{}}
\toprule
\textbf{Method} &
\textbf{MT-Bench} &
\textbf{HumanEval} &
\textbf{GSM8K} &
\makecell{\textbf{Overall}\\\textbf{Speedup}} \\
\midrule
\multicolumn{5}{c}{\textbf{Temperature = 0}} \\
\midrule
TALON
& 2.17$\times$
& 2.38$\times$
& 2.22$\times$
& 2.26$\times$ \\

\textbf{WETAP (Ours)}
& \textbf{2.44$\times$}
& \textbf{2.51$\times$}
& \textbf{2.50$\times$}
& \textbf{2.48$\times$} \\
\midrule
\multicolumn{5}{c}{\textbf{Temperature = 1}} \\
\midrule
TALON
& 1.79$\times$
& 1.31$\times$
& 1.55$\times$
& 1.55$\times$ \\

\textbf{WETAP (Ours)}
& \textbf{2.32$\times$}
& \textbf{2.40$\times$}
& \textbf{2.37$\times$}
& \textbf{2.36$\times$} \\
\bottomrule
\end{tabular}
\caption{Speedup comparison between TALON and WETAP.}
\label{tab:talon}
\end{table}

\paragraph{Comparison with TALON.}
To directly compare WETAP with the closest adaptive-tree method, we evaluate TALON~\citep{liu2026talon} via our best-effort reproduction under the same draft-token budget of 64 and max depth of 8 on LLaMA-3.1-8B-Instruct as its official code is unavailable. As shown in Table~\ref{tab:talon}, WETAP consistently outperforms TALON across tasks under different temperatures, achieving $2.48\times$ vs.\ $2.26\times$ overall speedup at Temperature = 0 and $2.36\times$ vs.\ $1.55\times$ at Temperature = 1. These results highlight the advantage of WETAP's entropy-guided dynamic width and probability--depth joint pruning over online confidence-gated construction, particularly under stochastic sampling.

\paragraph{Generalization to Qwen Models.} 
To evaluate generality beyond LLaMA on newer models, we test Qwen3-0.6B (draft) and Qwen3-8B (target) at Temperature = 0 with thinking mode disabled under width range $[8,64]$. As shown in Table~\ref{tab:qwen}, WETAP consistently achieves the highest speedup across all tasks. Specifically, WETAP reaches an overall speedup of $2.29\times$, outperforming other baselines. These results indicate that WETAP's adaptive construction and probability--depth joint pruning generalize well beyond the LLaMA family to Qwen models.

\begin{table}[t]
\centering
\small
\setlength{\tabcolsep}{3pt}
\renewcommand{\arraystretch}{1.05}
\begin{tabular}{@{}lcccc@{}}
\toprule
\textbf{Method} &
\textbf{MT-Bench} &
\textbf{HumanEval} &
\textbf{GSM8K} &
\makecell{\textbf{Overall}\\\textbf{Speedup}} \\
\midrule
SpecInfer     & 1.78$\times$ & 1.80$\times$ & 1.97$\times$ & 1.85$\times$ \\
MTAD          & 2.05$\times$ & 1.97$\times$ & 2.07$\times$ & 2.03$\times$ \\
OPT-Tree      & 2.10$\times$ & 1.99$\times$ & 2.14$\times$ & 2.08$\times$ \\
TALON         & 2.19$\times$ & 2.08$\times$ & 2.13$\times$ & 2.13$\times$ \\
\textbf{WETAP (Ours)} & \textbf{2.25$\times$} & \textbf{2.26$\times$} & \textbf{2.36$\times$} & \textbf{2.29$\times$} \\
\bottomrule
\end{tabular}
\caption{Generalization results on Qwen3 models.}
\label{tab:qwen}
\end{table}

\paragraph{Latency Breakdown in Draft Stage.} Table~\ref{tab:latency} reports the latency breakdown of the draft stage per SD round in WETAP, using LLaMA-3.1-8B-Instruct as the target model. The width-and-entropy calculation takes only $0.1$ ms, and the entire pruning procedure takes $1.9$ ms, accounting for $0.08\%$ and $1.55\%$ of the total draft-stage latency, respectively. Each stage in the total pruning procedure also incurs only marginal overhead, with all four stages taking less than $0.7$ ms. Together with the complexity analysis in Appendix D.5, these results show that probability-depth joint pruning introduces only lightweight overhead in both theory and practice.

The draft forward pass remains the dominant cost, taking $101.2$ ms and accounting for $82.41\%$ of the total latency. These results indicate that WETAP improves draft token tree construction and pruning with negligible additional overhead, thereby enabling higher overall speedup.

\begin{table}[t] 
\centering
\small
\setlength{\tabcolsep}{3pt}
\renewcommand{\arraystretch}{1.08}
\begin{tabularx}{\linewidth}{@{}>{\raggedright\arraybackslash}Xcc@{}}
\toprule
\textbf{Component} & \textbf{Latency (ms)} & \textbf{Ratio (\%)} \\
\midrule
Width-and-entropy Calculation & 0.1 & 0.08 \\
\addlinespace[1pt]
Pruning & 1.9 & 1.55 \\
\quad \textit{S1: Score-based Pruning} & 0.575 & 0.47 \\
\quad \textit{S2: Structure Completion} & 0.612 & 0.50 \\
\quad \textit{S3: Shallow-Leaf Refinement} & 0.554 & 0.45 \\
\quad \textit{S4: Fallback Pruning} & 0.142 & 0.12 \\
\addlinespace[1pt]
Draft Forward Pass & 101.2 & 82.41 \\
Others & 19.6 & 15.96 \\
\midrule
Total Draft Stage & 122.8 & 100.00 \\
\bottomrule
\end{tabularx}
\caption{Latency breakdown of the draft stage per SD round.}
\label{tab:latency}
\end{table}

\paragraph{Additional evaluations.} We also evaluate WETAP under max generation length 2048, harder math benchmarks AIME 2025 \citep{aime25} and MATH-500 \citep{lightman2024let}, varying batch sizes, and different draft-token budgets, with all results reported in Appendix D.

\section{Conclusion}
In this work, we propose WETAP, a training-free SD framework that adaptively constructs and prunes the draft token tree. Through empirical analysis, we find that layer-wise uncertainty affects the desired expansion width, adjacent-layer entropy exhibits strong persistence, and deeper tokens can retain acceptance potential even as cumulative probability decreases with depth. Motivated by these findings, WETAP introduces entropy-guided dynamic-width construction and probability-depth joint pruning, where previous-layer entropy determines the next-layer expansion width and depth information is incorporated in pruning to retain potentially acceptable tokens. Extensive experiments across datasets and model families demonstrate that WETAP consistently improves inference efficiency without additional training. 
\paragraph{Limitations.} Our evaluations use a single random seed without multi-run variance. In addition, extending WETAP to hybrid-attention architectures such as Qwen3.5 by architecture-specific tree-computation redesign is a promising direction for future work.

\section*{Acknowledgments}
This work was supported in part by the Science and Technology Program of Shenzhen under Grant ZDCY20250901112705007 and in part by the Nature and Science Funding of Guangdong Province under Grant 2026A1515011230.

\bibliography{aaai2027}

\clearpage
\setcounter{secnumdepth}{0}

\section{A. Pseudo Code of WETAP}\label{app:a}
Here, we give the detailed algorithms of entropy-guided dynamic-width construction and probability-depth joint pruning in WETAP in Algorithm~\ref{alg:dynamic_width} and~\ref{alg:prune}.

\begin{algorithm}[!t]
\caption{Entropy-Guided Dynamic-Width Tree Construction}
\label{alg:dynamic_width}
\begin{algorithmic}[1]
    \STATE \textbf{Input:} draft model $M_q$, input prefix $\mathbf{x}$, tree depth $L$, width range $[W_{\min}, W_{\max}]$, width coefficient $\gamma$
    \STATE \textbf{Output:} draft token tree $\mathcal{T}$

    \STATE $\mathcal{T} \leftarrow \{\mathrm{root}\}$
    \STATE $\mathcal{V}_0 \leftarrow \{\mathrm{root}\}$ \COMMENT{$\mathcal{V}_i$: retained tokens in layer $i$}
    \STATE $p(\mathrm{root}) \leftarrow 1$

    \FOR{$i = 1$ to $L$}
        \IF{$i = 1$}
            \STATE $W_i \leftarrow W_{\min}$
        \ELSE
            \STATE $W_i \leftarrow \mathrm{GetWidth}(H_{i-1}, [W_{\min}, W_{\max}], \gamma)$
        \ENDIF

       \STATE $\mathbf{Q}_i \leftarrow M_q(\mathcal{V}_{i-1})$
        \COMMENT{Parallel forward pass over all tokens in layer $i-1$}

        \STATE $\mathcal{C}_i \leftarrow \emptyset$
        \COMMENT{$\mathcal{C}_i$: all candidate child tokens for layer $i$}
        \COMMENT{Compute in parallel}
        \FOR{$v \in \mathcal{V}_{i-1}$} 
            \FOR{$y \in \mathrm{Vocab}$}
                \STATE Create a child token $u=(v,y)$
                \STATE $p(u) \leftarrow p(v) \cdot \mathbf{Q}_i[v,y]$
                \STATE $\mathcal{C}_i \leftarrow \mathcal{C}_i \cup \{u\}$
            \ENDFOR
        \ENDFOR

        \STATE $\mathcal{V}_i \leftarrow \mathrm{Sampling}(\mathcal{C}_i, p, W_i)$
        \COMMENT{Select $W_i$ child tokens multinomially by cumulative probability}
        \STATE $\mathcal{T} \leftarrow \mathcal{T} \cup \mathcal{V}_i$
        \STATE $H_i \leftarrow \mathrm{GetEntropy}(\{p(u)\mid u \in \mathcal{V}_i\})$
    \ENDFOR
    \RETURN $\mathcal{T}$
\end{algorithmic}
\end{algorithm}

\begin{algorithm}[!t]
\caption{Probability-Depth Joint Tree Pruning}
\label{alg:prune}
\begin{algorithmic}[1]
    \STATE \textbf{Input:} token tree $\mathcal{T}$, cumulative probabilities $\mathbf{Q}$, token budget $B$, maximum depth $L$, pruning weight $\alpha$
    \STATE \textbf{Output:} pruned token tree $\mathcal{T}_{\mathrm{pruned}}$
    
    \COMMENT{Stage 1: score-based pruning}
    \FOR{$v \in \mathcal{T}$}
        \STATE $\tilde{p}_v \leftarrow \mathrm{Normalize}(Q_v)$
        \STATE $l_v \leftarrow d_v / L$
        \STATE $S_v \leftarrow \alpha \tilde{p}_v + (1-\alpha)l_v$
    \ENDFOR

    \STATE $\mathcal{V} \leftarrow \mathrm{TopK}(\mathcal{T}, \mathbf{S}, B)$
    
    \COMMENT{Stage 2: structure completion}
    \FOR{$v \in \mathcal{V}$}
        \STATE $u \leftarrow v.\mathrm{parent}$
        \WHILE{$u \neq \mathrm{NULL}$ and $u \notin \mathcal{V}$}
            \STATE $\mathcal{V} \leftarrow \mathcal{V} \cup \{u\}$
            \STATE $u \leftarrow u.\mathrm{parent}$
        \ENDWHILE
    \ENDFOR
   
    \COMMENT{Stage 3: shallow-leaf refinement}
    \WHILE{$|\mathcal{V}| > B$}
        \STATE $\mathcal{L}_{\mathrm{shallow}} \leftarrow \{v \in \mathcal{V} \mid v.\mathrm{is\_leaf} \text{ and } d_v < L\}$
        \IF{$\mathcal{L}_{\mathrm{shallow}} = \emptyset$}
            \STATE \textbf{break}
        \ENDIF
        \STATE $v_{\mathrm{remove}} \leftarrow \arg\min_{v \in \mathcal{L}_{\mathrm{shallow}}} (d_v, Q_v)$
        \STATE $\mathcal{V} \leftarrow \mathcal{V} \setminus \{v_{\mathrm{remove}}\}$
    \ENDWHILE
    
    \COMMENT{Stage 4: fallback pruning}
    \WHILE{$|\mathcal{V}| > B$}
        \STATE $\mathcal{L}_{\mathrm{leaf}} \leftarrow \{v \in \mathcal{V} \mid v.\mathrm{is\_leaf}\}$
        \STATE $v_{\mathrm{remove}} \leftarrow \arg\min_{v \in \mathcal{L}_{\mathrm{leaf}}} Q_v$
        \STATE $\mathcal{V} \leftarrow \mathcal{V} \setminus \{v_{\mathrm{remove}}\}$
    \ENDWHILE
    
    \STATE $\mathcal{T}_{\mathrm{pruned}} \leftarrow \mathrm{InducedTree}(\mathcal{T}, \mathcal{V})$
    \RETURN $\mathcal{T}_{\mathrm{pruned}}$
\end{algorithmic}
\end{algorithm}

\section{B. Experimental Setups}\label{app:b}

\subsection{B.1 Dataset Configurations}\label{app:b1}

Our experiments mainly evaluate the effectiveness of WETAP on different categories of tasks including multi-round dialogue, mathematical reasoning and code programming. Specifically, we choose MT-Bench which includes diverse open-ended dialogue questions to evaluate conversational ability, HumanEval which includes hand-written programming problems to evaluate the code generation ability, and GSM8K which includes grade-school math problems to evaluate the arithmetic and reasoning ability. For harder mathematical tasks in Appendix D, we additionally evaluate on AIME 2025 comprising 30 competition-level math problems, and MATH-500 consisting of 500 challenging math problems.

\subsection{B.2 Model Configurations}\label{app:b2}

We conduct the main experiments using LLaMA-3 series models. Specifically, we use LLaMA-3.2-1B-Instruct as the draft model, and use LLaMA-3.1-8B-Instruct and LLaMA-3.1-70B-Instruct as target models. All models are loaded in float-16 precision. WETAP directly uses these models without additional modules, training, or fine-tuning. For the generalization experiments on the Qwen model family, we use Qwen3-0.6B as the draft model and Qwen3-8B as the target model in the main paper, with both models loaded in bfloat-16 precision. In Appendix D, we also evaluate Qwen2.5-7B-Instruct and Qwen2.5-32B-Instruct in bfloat-16 precision.

\subsection{B.3 Evaluation Metrics}\label{app:b3}
We use mean generated length $M$ and wall-time speedup over vanilla autoregressive decoding as evaluation metrics. The mean generated length $M$ denotes the average number of tokens generated per SD iteration, including accepted draft tokens and one additional token sampled from the target model. The speedup ratio measures the relative inference acceleration over vanilla decoding.

\subsection{B.4 Inference Setup}\label{app:b4}
All methods are implemented in Python with PyTorch and HuggingFace under the same inference framework. Experiments with different target models are conducted with different hardware settings. For LLaMA-3.1-8B-Instruct and Qwen3-8B, we use a single NVIDIA L20 GPU with 48GB memory. For LLaMA-3.1-70B-Instruct and Qwen2.5-32B-Instruct, we use two NVIDIA A800 GPUs with 80GB memory. For inference, we use a batch size of 1, which is consistent with common SD evaluation settings. For fair comparison, all SD methods in the comparison are evaluated under the same model pair and hardware setting. 

For baselines, DSBD uses its memory-saving single-path beam variant, OPT-Tree uses max depth 8 with marginal-gain early stopping ($\delta=0.5$), and TALON is evaluated via our best-effort reproduction under the same draft-token budget of 64 and max depth of 8 because its official code is unavailable.

\section{C. Methodological Comparison with Related SD Methods}
\label{app:method_comparison}

This section compares WETAP with closely related SD methods in terms of tree construction, pruning, and training requirements. Table~\ref{tab:method_comparison} summarizes the key methodological differences from the perspectives above. Here, ``Dynamic Construction Width'' indicates whether the expansion width is adjusted across layers during tree construction, while ``Pruning'' indicates whether the method performs a separate post-construction pruning to satisfy a predefined token budget.

Notably, although DSBD is named dynamic-width speculative beam decoding, its dynamic width refers to the layer-wise number of beams expected to be accepted during verification, while its draft token tree is constructed with a fixed width. Therefore, DSBD is categorized as fixed-width construction in Table~\ref{tab:method_comparison}.

\begin{table*}[t]
\centering
\setlength{\tabcolsep}{4pt}
\begin{tabularx}{\textwidth}{@{}lccc
>{\raggedright\arraybackslash}X
>{\raggedright\arraybackslash}X@{}}
\toprule
\textbf{Method} &
\makecell{\textbf{Training}\\\textbf{free}} &
\makecell{\textbf{Dynamic}\\\textbf{Construction Width}} &
\makecell{\textbf{Pruning}} &
\textbf{Tree Construction Method} &
\textbf{Pruning Method} \\
\midrule
DSBD &
\cmark & \xmark & \xmark &
Fixed beam-width construction &
N/A \\

MTAD &
\cmark & \xmark & \xmark &
Fixed-width token tree &
N/A \\

SpecExec &
\cmark & \cmark & \cmark &
Probability-based filtering of tokens &
Probability-only pruning to budget \\

OPT-Tree &
\cmark & \xmark & \cmark &
Fixed width $n$ by cumulative probability &
Probability-only pruning to budget \\

EAGLE-2 &
\xmark & \xmark & \cmark &
Fixed-width $k{\times}b$ expansion &
Probability-only pruning to budget \\

TALON &
\cmark & \cmark & \xmark &
Confidence-gated adaptive expansion under budget &
N/A \\

\textbf{WETAP} &
\textbf{\cmark} & \textbf{\cmark} & \textbf{\cmark} &
\textbf{Entropy-guided dynamic width} &
\textbf{Probability-depth joint pruning} \\
\bottomrule
\end{tabularx}
\caption{Methodological comparison between WETAP and related tree-based SD methods in terms of tree construction and pruning methods.}
\label{tab:method_comparison}
\end{table*}

\paragraph{SpecExec.} SpecExec constructs a draft token tree under a fixed token budget $K$ and a maximum depth $D$. During construction, it prioritizes expanding candidate tokens with high cumulative probabilities. For each layer expansion, once the candidate tree reaches the token budget, SpecExec sets a threshold according to the current $K$-th largest cumulative draft probability, so newly generated candidate tokens below this threshold are not added to the tree. The final draft tree is obtained by probability-only pruning, where only the $K$ tokens with the largest cumulative draft probabilities are retained. Therefore, SpecExec performs probability-based filtering of candidate tokens during construction and probability-only pruning at the end. This probability-only design biases both construction and pruning toward shallow high-probability tokens and may discard deeper tokens that retain acceptance potential despite lower cumulative probabilities.

\paragraph{MTAD.} MTAD aims to approximate multi-token joint decoding. Its basic version only generates a draft sequence with the draft model. Its multi-candidate extension uses beam sampling to form a candidate tree, where the layer width is predefined and fixed. The resulting candidate tree is directly used for verification without an explicit pruning. Therefore, its candidate budget is determined by the predefined beam width and draft length, rather than by adaptive pruning. This fixed-width expansion does not adapt to layer-wise uncertainty or refine the initially allocated candidate budget through pruning.

\paragraph{OPT-Tree.} OPT-Tree constructs an adaptive draft tree under a fixed node budget $n$. During construction, it repeatedly expands the current candidate tree and retains the top-$n$ candidate tokens with the largest cumulative probabilities to form each new layer. At each drafting step, OPT-Tree selects the top-$n$ tokens with the largest cumulative probabilities from the current tree and computes the expected acceptance length $E_{\mathrm{sub}}(T,n)$. The construction stops when the gain of $E_{\mathrm{sub}}(T,n)$ over the previous drafting step falls below the threshold $\delta$. Finally, OPT-Tree selects the $n$ tokens with the largest cumulative probabilities to form the final draft tree. Therefore, OPT-Tree uses a fixed top-$n$ expansion strategy during construction and prunes the final tree solely by cumulative probability, which does not adapt to layer-wise uncertainty and may discard potentially acceptable deep-layer tokens.

\paragraph{EAGLE-2.} Although EAGLE-style methods mainly focus on trained draft modules with feature-level prediction, EAGLE-2 also involves token-tree construction and pruning. During construction, EAGLE-2 adopts a fixed-width expansion strategy: in each layer, it selects the top-$k$ tokens with the highest draft probabilities and expands each of them with $b$ child tokens, resulting in a fixed layer width of $k \times b$. After constructing the token tree, EAGLE-2 retains the top-$m$ tokens with the largest cumulative probabilities for the final token tree. Therefore, EAGLE-2 still relies on fixed-width expansion and probability-only pruning. This design does not adapt the expansion width to layer-wise uncertainty. Moreover, since only high-probability tokens in each layer are allowed to expand children, it further amplifies the dependence on draft probability and may overlook potentially acceptable deep-layer tokens as cumulative probability decreases with depth.

\paragraph{TALON.}
TALON performs budget-driven adaptive tree construction through confidence-gated expansion. It uses relative cumulative draft probabilities to determine which candidate tokens are eligible for further expansion, allowing the tree width and depth to adapt dynamically under a fixed global token budget. Unlike generate-then-prune methods, TALON directly constructs the final tree within the budget and does not require post-construction pruning. Although its relative probability gating implicitly reflects the concentration of candidate probabilities, it does not explicitly account for the acceptance potential of deeper tokens with lower cumulative draft probabilities.

\paragraph{Summary.}
Existing methods mainly follow three strategies: predefined fixed-width construction, generate-then-prune tree optimization, and budget-constrained adaptive construction. Fixed-width methods do not adapt candidate-token allocation to layer-wise uncertainty, while probability-only pruning may overemphasize shallow high-probability tokens. TALON improves construction adaptivity through confidence-gated width--depth allocation, but does not explicitly account for the acceptance potential of deeper tokens with lower cumulative draft probabilities.

In contrast, WETAP jointly improves tree construction and post-construction pruning. It uses adjacent-layer entropy persistence to determine the next-layer expansion width and applies probability-depth joint pruning to reallocate the fixed budget toward potentially acceptable deeper tokens. Thus, WETAP explicitly accounts for both layer-wise uncertainty during construction and the acceptance potential of deeper tokens with lower cumulative probabilities during pruning.

\section{D. Additional Experiments and Analysis}\label{app:c}

\subsection{D.1 Generality of Empirical Observations}\label{app:generality}

\begin{figure}[t]
  \centering

  \begin{minipage}{\linewidth}
    \centering
    \includegraphics[width=\linewidth,height=0.16\textheight,keepaspectratio]{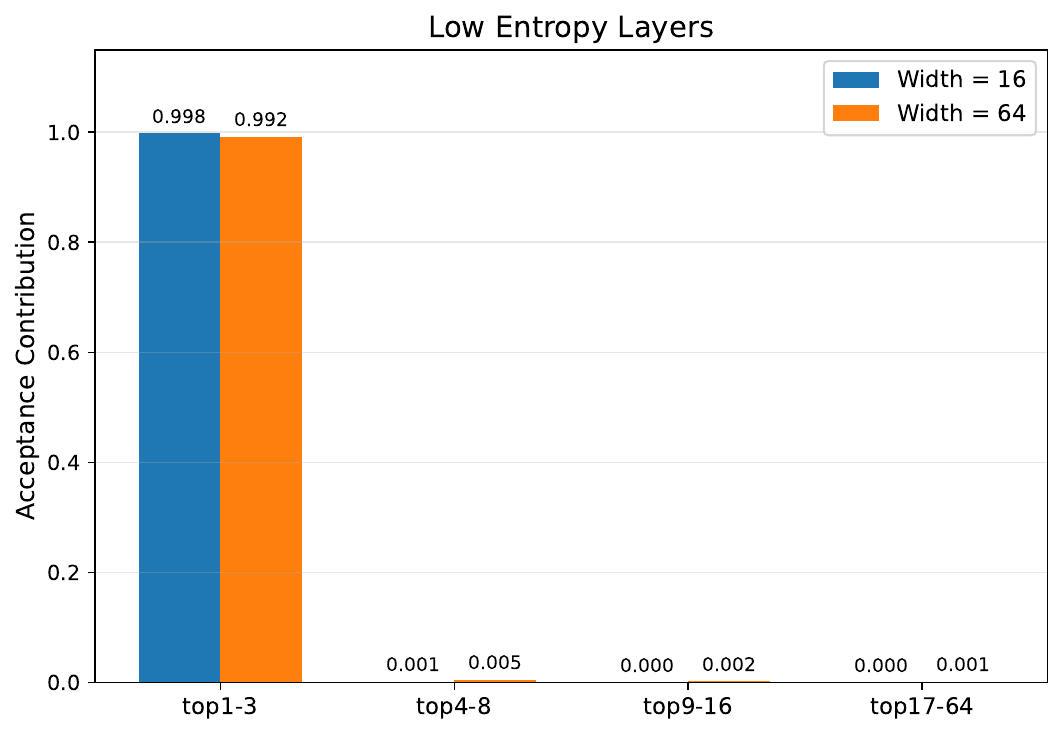}
    
    (a) Low-entropy layers.
  \end{minipage}

  \vspace{0.4em}

  \begin{minipage}{\linewidth}
    \centering
    \includegraphics[width=\linewidth,height=0.16\textheight,keepaspectratio]{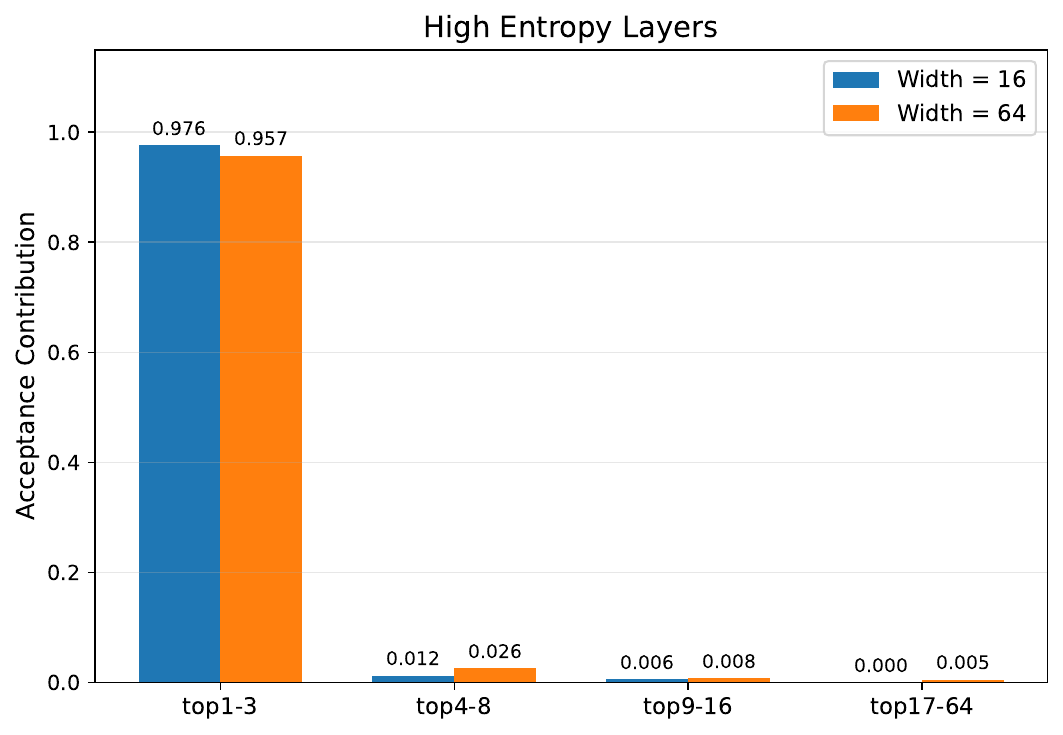}
    
    (b) High-entropy layers.
  \end{minipage}

  \caption{Acceptance contribution of different intervals in low-entropy and high-entropy layers with different widths on GSM8K.}
  \label{fig:entropy_motivation_gsm8k}
\end{figure}

\begin{figure}[t]
  \centering

  \begin{minipage}{\linewidth}
    \centering
    \includegraphics[width=\linewidth,height=0.16\textheight,keepaspectratio]{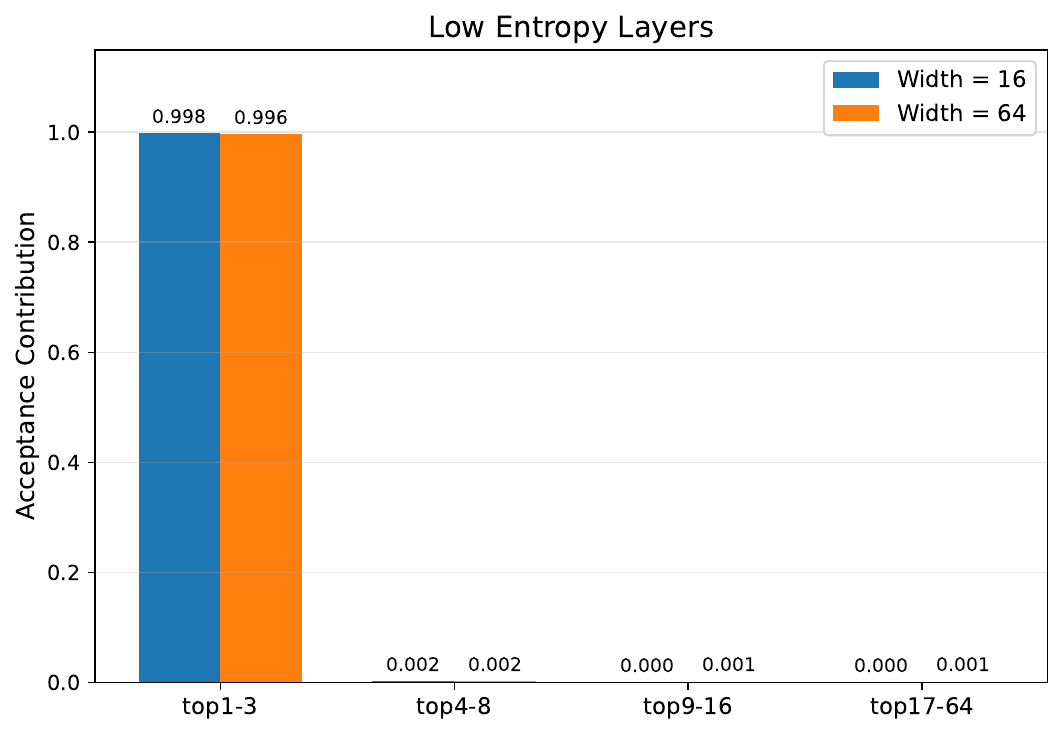}
    
    (a) Low-entropy layers.
  \end{minipage}

  \vspace{0.4em}

  \begin{minipage}{\linewidth}
    \centering
    \includegraphics[width=\linewidth,height=0.16\textheight,keepaspectratio]{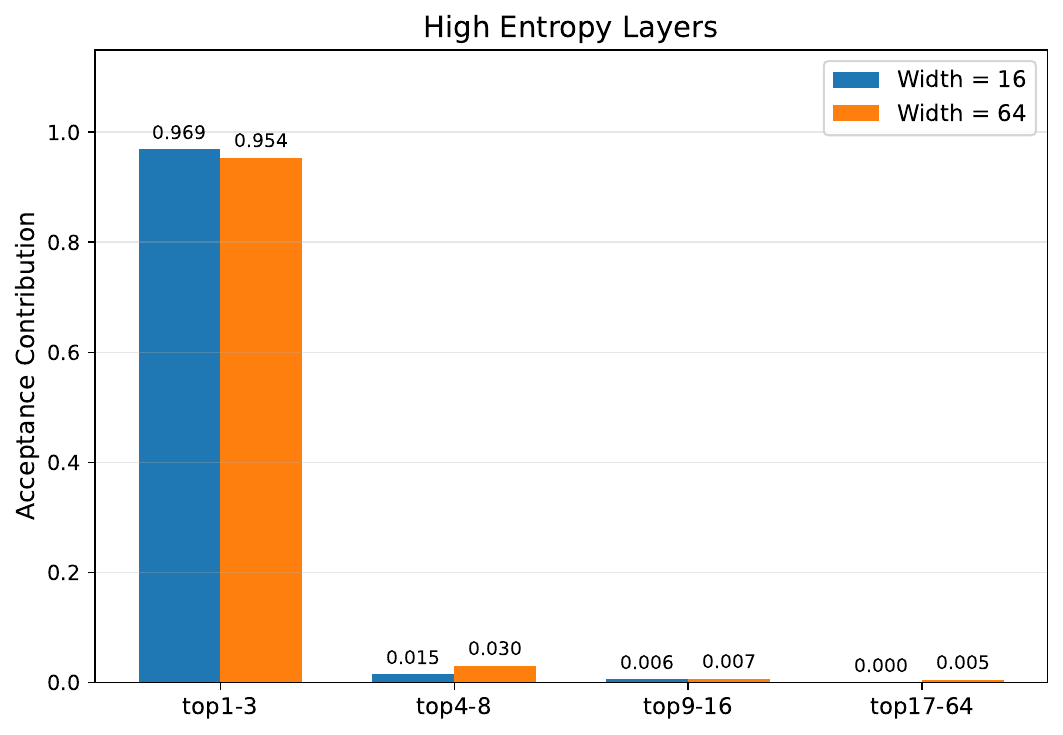}
    
    (b) High-entropy layers.
  \end{minipage}

  \caption{Acceptance contribution of different intervals in low-entropy and high-entropy layers with different widths on HumanEval.}
  \label{fig:entropy_motivation_humaneval}
\end{figure}

\begin{table}[t]
\centering
\fontsize{9.5pt}{11pt}\selectfont
\setlength{\tabcolsep}{4pt}
\renewcommand{\arraystretch}{1.02}
\begin{tabular}{@{}lcc@{}}
\hline
Layer $t$ State
& Layer $t\!+\!1$ Low 
& Layer $t\!+\!1$ High\\
\hline
\textbf{Low Entropy}  & \textbf{91.5\%} & 8.5\% \\
\textbf{High Entropy} & 4.8\% & \textbf{95.2\%} \\
\hline
\end{tabular}
\caption{Transition probabilities of layer-wise entropy states from layer $t$ to layer $t+1$ on GSM8K.}
\label{tab:entropy_transition_gsm8k}
\end{table}

\begin{table}[t]
\centering
\fontsize{9.5pt}{11pt}\selectfont
\setlength{\tabcolsep}{4pt}
\renewcommand{\arraystretch}{1.02}
\begin{tabular}{@{}lcc@{}}
\hline
Layer $t$ State
& Layer $t\!+\!1$ Low 
& Layer $t\!+\!1$ High\\
\hline
\textbf{Low Entropy}  & \textbf{91.5\%} & 8.5\% \\
\textbf{High Entropy} & 5.3\% & \textbf{94.7\%} \\
\hline
\end{tabular}
\caption{Transition probabilities of layer-wise entropy states from layer $t$ to layer $t+1$ on HumanEval.}
\label{tab:entropy_transition_humaneval}
\end{table}

To examine the generality of observations in Section 3, we further evaluate them on HumanEval and GSM8K under the same configuration. The results show that both entropy-dependent width demand and adjacent-layer entropy persistence consistently hold across datasets.

\paragraph{Entropy-dependent width demand.} As shown in Figure~\ref{fig:entropy_motivation_gsm8k} and Figure~\ref{fig:entropy_motivation_humaneval}, the entropy-dependent width demand consistently holds across datasets. In low-entropy layers, acceptance is highly concentrated on top-ranked tokens: the top-3 tokens contribute 0.998 and 0.992 of the total acceptance on GSM8K under widths 16 and 64, respectively, and 0.998 and 0.996 on HumanEval. Accordingly, increasing the width brings only marginal gains in low-entropy layers. In contrast, high-entropy layers show more dispersed acceptance potential. Increasing the width from 16 to 64 raises the contribution of non-top-3 tokens from
0.018 to 0.039 on GSM8K, and from 0.021 to 0.042 on HumanEval. These consistent trends confirm that the desired expansion width is related to layer-wise uncertainty, rather than being specific to a single dataset.

\paragraph{Adjacent-layer entropy persistence.} The transition matrices in Table~\ref{tab:entropy_transition_gsm8k} and Table~\ref{tab:entropy_transition_humaneval} show that adjacent-layer entropy persistence consistently holds across datasets. On GSM8K, a low-entropy layer is followed by another low-entropy layer with a probability of 91.5\%, while a high-entropy layer remains high-entropy in the next layer with a probability of 95.2\%. Similarly, on HumanEval, the corresponding transition probabilities are 91.5\% and 94.7\%, respectively. In contrast, entropy-state switches are much less frequent. These results indicate that the entropy state of layer $t$ is a stable predictive signal for estimating the uncertainty of layer $t+1$ across datasets.

\subsection{D.2 Efficiency under Different Batch Sizes}
\label{subsec:batch_size}

\begin{table}[t]
\centering
\setlength{\tabcolsep}{5pt}
\renewcommand{\arraystretch}{1.08}
\begin{tabular}{@{}lccccc@{}}
\toprule
\multirow{2}{*}{\textbf{Method}} &
\multicolumn{5}{c}{\textbf{Batch Size}} \\
\cmidrule(lr){2-6}
& \textbf{1} & \textbf{2} & \textbf{4} & \textbf{6} & \textbf{8} \\
\midrule
MTAD
& 2.12$\times$
& 2.10$\times$
& 1.64$\times$
& 1.42$\times$
& 1.32$\times$ \\

OPT-Tree
& 2.18$\times$
& 2.06$\times$
& 1.60$\times$
& 1.41$\times$
& 1.35$\times$ \\

\textbf{WETAP}
& \textbf{2.44$\times$}
& \textbf{2.37$\times$}
& \textbf{1.96$\times$}
& \textbf{1.77$\times$}
& \textbf{1.53$\times$} \\
\bottomrule
\end{tabular}
\caption{Speedup of different methods under varying batch sizes.}
\label{tab:batch_size}
\end{table}

For batched inference, all three methods retain the same tree configurations and generation procedures as in the batch-size-1 setting, without introducing any batch-specific optimization. As shown in Table~\ref{tab:batch_size}, as the batch size increases, the speedup of all methods gradually decreases. This trend is expected because none of these methods is specifically designed for batched inference, while processing multiple token trees simultaneously introduces greater verification and scheduling complexity.

Despite this degradation, WETAP consistently achieves the highest speedup across all batch sizes, reaching $2.44\times$, $2.37\times$, $1.96\times$, $1.77\times$, and $1.53\times$ for batch sizes 1, 2, 4, 6, and 8, respectively. These results demonstrate that WETAP maintains a clear efficiency advantage over OPT-Tree and MTAD under different batch settings.

\subsection{D.3 Comparison with Fixed-Width Construction}

To further evaluate the effectiveness of entropy-guided dynamic-width construction, we compare WETAP with several fixed-width variants using widths of 16, 32, 64, and 128. All variants follow the same tree depth, pruning strategy, and draft-token budget, and differ only in the layer-wise expansion width during tree construction.

\begin{figure}[t]
    \centering
    \includegraphics[width=\linewidth]{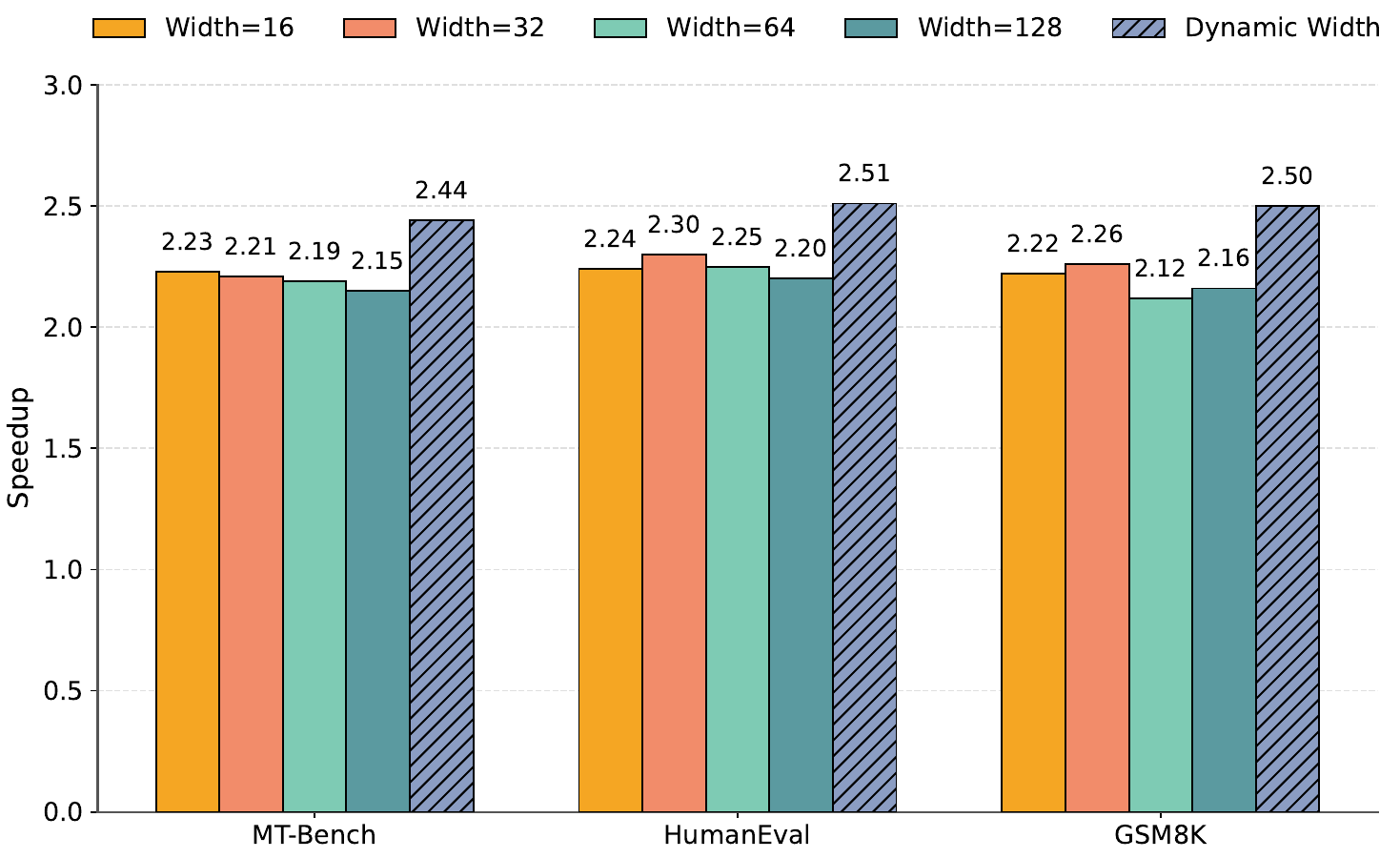}
    \caption{Speedup comparison between WETAP's dynamic-width construction and fixed-width variants.}
    \label{fig:fixed_width}
\end{figure}

As shown in Figure~\ref{fig:fixed_width}, WETAP consistently achieves the highest speedup across MT-Bench, HumanEval, and GSM8K, reaching $2.44\times$, $2.51\times$, and $2.50\times$, respectively. In contrast, no single fixed width performs best across all tasks. A small fixed width may provide insufficient candidate-token exploration in high-uncertainty layers, whereas an excessively large width introduces unnecessary drafting cost in low-uncertainty layers. By adapting the expansion width according to layer-wise uncertainty, WETAP better balances candidate-token coverage and computational cost, resulting in more efficient token-tree construction.

\subsection{D.4 Performance under Different Draft-Token Budgets}

In the main experiments, we set the draft-token budget to 64 following common settings in tree-based methods, rather than selecting it through method-specific tuning. To further evaluate the robustness of different methods to the token budget, we compare WETAP with MTAD, OPT-Tree, and SpecInfer under budgets of 32, 48, 64, 96, and 128.

\begin{figure}[t]
    \centering
    \includegraphics[width=\linewidth]{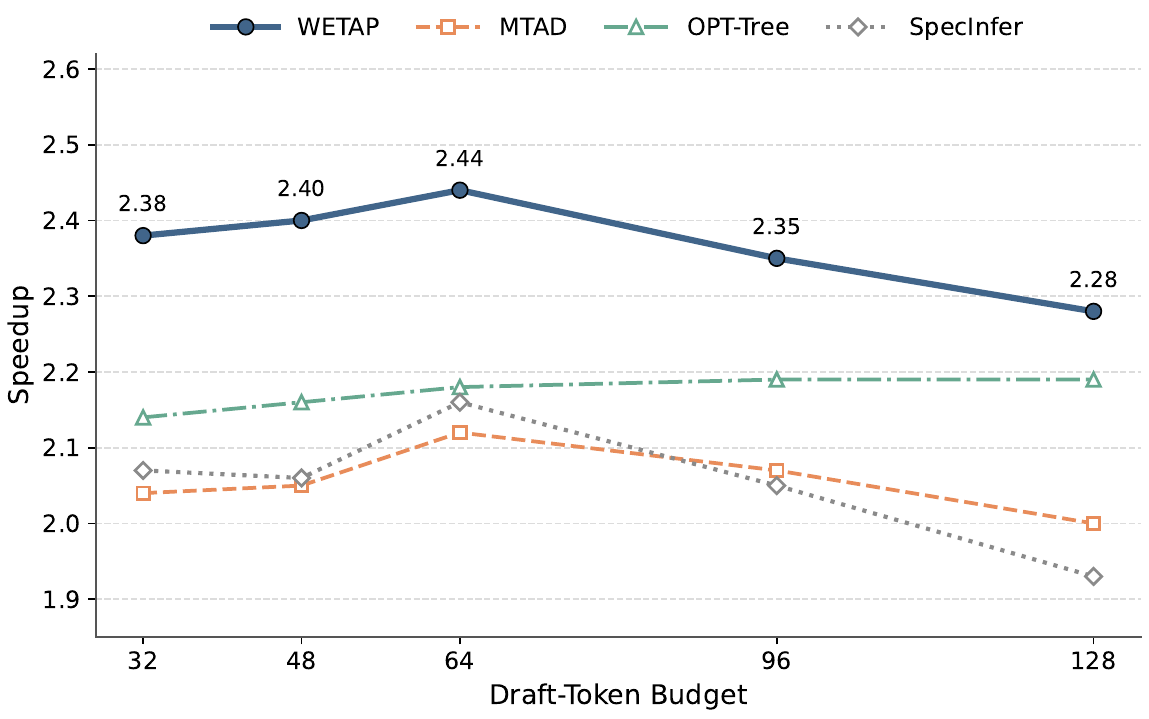}
    \caption{Speedup of different methods under varying draft-token budgets.}
    \label{fig:different_budgets}
\end{figure}

As shown in Figure~\ref{fig:different_budgets}, a small token budget limits the number of draft tokens available for verification and therefore provides insufficient candidate-token coverage, while an excessively large budget increases drafting and verification costs. Consequently, a budget of 64 achieves a favorable balance between candidate-token coverage and computational overhead. Under this setting, WETAP reaches its highest speedup of $2.44\times$. MTAD and SpecInfer also attain their best performance at the same budget, with speedups of $2.12\times$ and $2.16\times$, respectively. OPT-Tree achieves a comparable speedup of $2.18\times$ at budget 64 and reaches its maximum of $2.19\times$ at larger budgets.

In addition, WETAP also consistently outperforms all baselines across the evaluated budgets, achieving $2.38\times$, $2.40\times$, $2.44\times$, $2.35\times$, and $2.28\times$ speedup under budgets of 32, 48, 64, 96, and 128, respectively. This consistent advantage demonstrates that entropy-guided dynamic-width construction and probability-depth joint pruning remain effective under different draft-token budgets.

\subsection{D.5 Complexity Analysis of Tree Pruning Strategy}\label{subsec:complexity}

Regarding the complexity of probability-depth joint pruning, we assume that the token tree contains $N$ tokens across $D$ layers, and the goal is to prune it to the token budget $B$. 

The pruning procedure consists of four stages:

\begin{enumerate}
    \item \textbf{Score-based pruning.} 
    WETAP first selects the top-$B$ tokens according to the probability-depth joint score, which incurs a complexity of $\mathcal{O}(N \log N)$.

    \item \textbf{Structure completion.} 
    Since score-based pruning may discard required parent tokens, WETAP supplements omitted ancestors to preserve the structural validity of the token tree. This stage traverses the selected tokens and their ancestors, with a complexity of $\mathcal{O}(N)$.

    \item \textbf{Shallow-leaf refinement.} 
    After structure completion, the number of retained tokens may exceed $B$. 
    WETAP then removes leaf tokens from shallow to deep layers, which has a complexity of $\mathcal{O}(N)$.

    \item \textbf{Fallback pruning.} 
    If the number of remaining tokens is still larger than $B$, WETAP further removes leaf tokens with the lowest cumulative probabilities until the budget constraint is satisfied. This stage has a complexity of $\mathcal{O}(N \log N)$.
\end{enumerate}

In summary, the overall complexity of the proposed pruning strategy is $\mathcal{O}(N \log N)$, which is in the same complexity class as common probability-only pruning. 
Therefore, WETAP retains more potentially acceptable tokens without increasing the asymptotic pruning overhead. This is also consistent with the latency breakdown of probability-depth joint pruning in Section 5.4, where the entire pruning procedure accounts for only a small part of the draft-stage latency.

\subsection{D.6 Performance under Longer Generation Length}
\label{subsec:longer_gen}

\begin{table}[t]
\centering
\small
\setlength{\tabcolsep}{3pt}
\renewcommand{\arraystretch}{1.05}
\begin{tabular}{@{}lcccc@{}}
\toprule
\textbf{Method} &
\textbf{MT-Bench} &
\textbf{HumanEval} &
\textbf{GSM8K} &
\makecell{\textbf{Overall}\\\textbf{Speedup}} \\
\midrule
OPT-Tree
& 2.19$\times$
& 2.09$\times$
& 2.13$\times$
& 2.14$\times$ \\

\textbf{WETAP (Ours)}
& \textbf{2.34$\times$}
& \textbf{2.32$\times$}
& \textbf{2.37$\times$}
& \textbf{2.34$\times$} \\
\bottomrule
\end{tabular}
\caption{Speedup comparison at maximum generation length 2048.}
\label{tab:longer_gen}
\end{table}

To examine whether WETAP remains effective under longer generation lengths, we increase the maximum generation length from 1024 to 2048. As shown in Table~\ref{tab:longer_gen}, WETAP consistently outperforms OPT-Tree across all tasks, achieving $2.34\times$, $2.32\times$, and $2.37\times$ speedup on MT-Bench, HumanEval, and GSM8K, respectively. These results demonstrate that WETAP maintains its efficiency advantage even under longer generation lengths.

\subsection{D.7 Evaluation on Harder Mathematical Tasks}
\label{subsec:math_benchmarks}

\begin{table}[t]
\centering
\small
\setlength{\tabcolsep}{5pt}
\renewcommand{\arraystretch}{1.05}
\begin{tabular}{@{}lccc@{}}
\toprule
\textbf{Method} &
\textbf{AIME 2025} &
\textbf{MATH-500} &
\makecell{\textbf{Overall}\\\textbf{Speedup}} \\
\midrule
MTAD
& 2.12$\times$
& 1.98$\times$
& 2.05$\times$ \\

OPT-Tree
& 2.17$\times$
& 2.06$\times$
& 2.12$\times$ \\

\textbf{WETAP (Ours)}
& \textbf{2.27$\times$}
& \textbf{2.29$\times$}
& \textbf{2.28$\times$} \\
\bottomrule
\end{tabular}
\caption{Speedup comparison on AIME 2025 and MATH-500.}
\label{tab:math_benchmarks}
\end{table}

We further evaluate WETAP on two more challenging mathematical reasoning tasks, AIME 2025 and MATH-500. As shown in Table~\ref{tab:math_benchmarks}, WETAP achieves $2.27\times$ on AIME 2025 and $2.29\times$ on MATH-500, consistently outperforming both OPT-Tree and MTAD. These results confirm that WETAP's adaptive tree construction and pruning remain effective and consistently outperform other baselines on more challenging tasks.

\subsection{D.8 Generalization to Qwen2.5 Models}
\label{subsec:qwen25}

\begin{table}[t]
\centering
\small
\setlength{\tabcolsep}{3pt}
\renewcommand{\arraystretch}{1.05}
\begin{tabular}{@{}lcccc@{}}
\toprule
\textbf{Method} &
\textbf{MT-Bench} &
\textbf{HumanEval} &
\textbf{GSM8K} &
\makecell{\textbf{Overall}\\\textbf{Speedup}} \\
\midrule
DSBD
& 1.16$\times$
& 1.17$\times$
& 1.10$\times$
& 1.14$\times$ \\

SpecInfer
& 1.87$\times$
& 2.41$\times$
& 2.62$\times$
& 2.30$\times$ \\

MTAD
& 2.31$\times$
& 2.63$\times$
& 2.92$\times$
& 2.62$\times$ \\

OPT-Tree
& 2.28$\times$
& 2.69$\times$
& 2.89$\times$
& 2.62$\times$ \\

\textbf{WETAP (Ours)}
& \textbf{2.50$\times$}
& \textbf{2.92$\times$}
& \textbf{3.12$\times$}
& \textbf{2.85$\times$} \\
\bottomrule
\end{tabular}
\caption{Generalization results on Qwen2.5 models.}
\label{tab:qwen25}
\end{table}

In addition to the Qwen3 generalization reported in the main paper, we evaluate WETAP with Qwen2.5-7B-Instruct as the draft model and Qwen2.5-32B-Instruct as the target model at Temperature = 0. As shown in Table~\ref{tab:qwen25}, WETAP achieves the highest speedup across all tasks, reaching $2.50\times$, $2.92\times$, and $3.12\times$ on MT-Bench, HumanEval, and GSM8K, respectively. These results further demonstrate that WETAP consistently outperforms tree-based baselines and generalizes well across different Qwen model pairs.

\section{E. A Simple Pruning Example}
\label{app:d}

\begin{figure}[t]
    \centering
    \includegraphics[width=\linewidth, height=0.7\textheight, keepaspectratio]{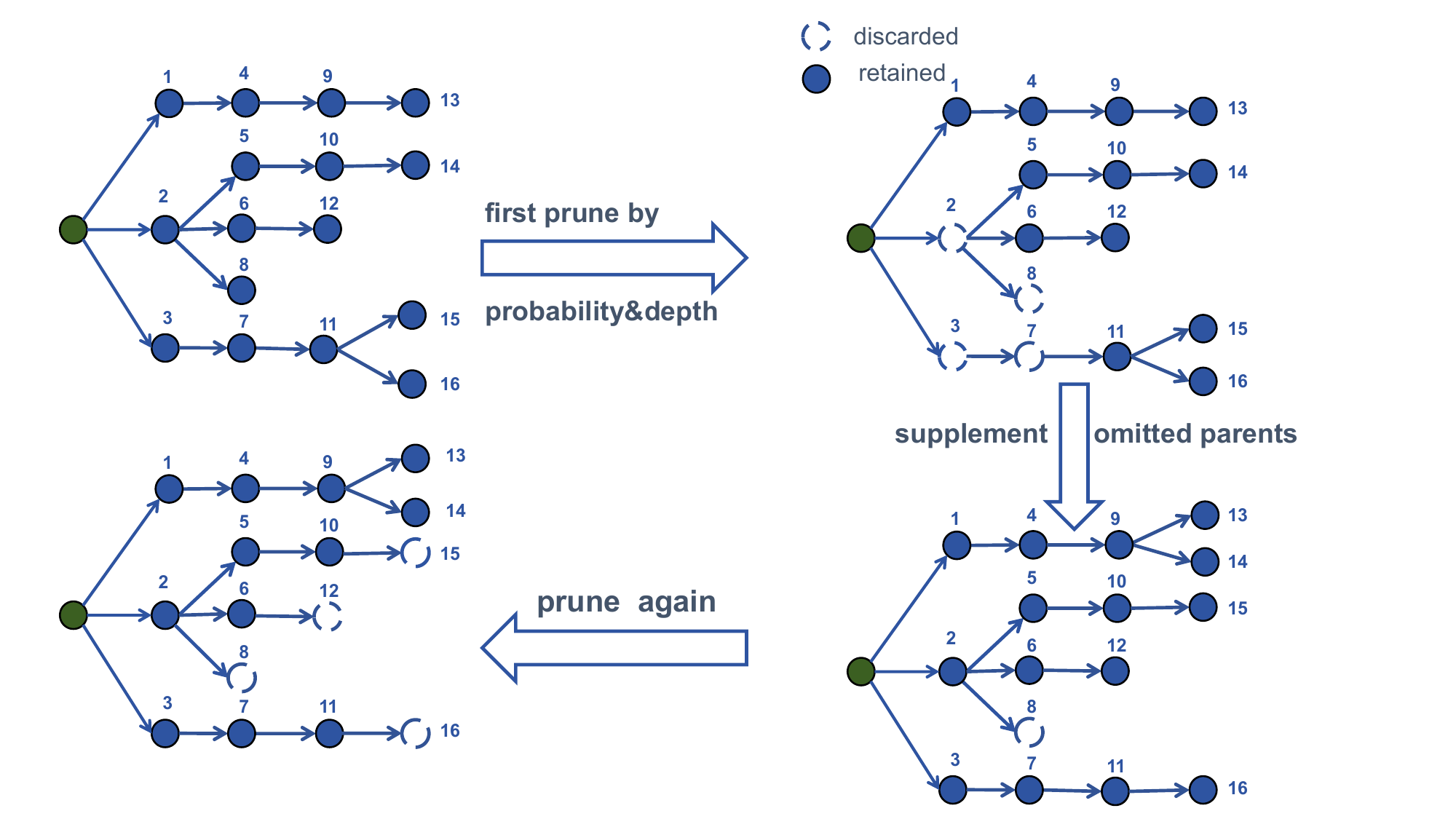}
    \caption{A simple example of probability-depth joint pruning to the predefined token budget, including score-based pruning, structure completion, shallow-leaf refinement and fallback pruning.}
    \label{fig:visualization}
\end{figure}

In this section, we provide a simple example to illustrate the four-stage pruning-and-repair procedure in WETAP. 

We configure the tree depth as $4$, the width range as $W \in [3,6]$, and the token budget as $B=12$. As shown in the top-left part of Figure~\ref{fig:visualization}, WETAP first constructs a draft token tree with dynamic widths $3$, $5$, $4$, and $4$ for the four layers, resulting in $16$ draft tokens before pruning. Note that the order of tokens in the same layer are ranked by their cumulative probabilities, where smaller indices denote higher probabilities.

Since the number of tokens exceeds the budget $B=12$, WETAP first performs \emph{score-based pruning} according to the probability-depth joint score, as shown in the top-right part. However, this step may discard necessary parent tokens. For example, the parent tokens $2$, $3$, and $7$ of retained tokens $5$, $6$, and $11$ are omitted, which breaks the structural validity of the token tree. Therefore, WETAP applies \emph{structure completion} by supplementing these omitted parent tokens, as shown in the bottom-right part.

After structure completion, the number of retained tokens may exceed the budget again. 
WETAP then applies \emph{shallow-leaf refinement}, which removes shallow leaf tokens first because they lie on shorter draft paths and contribute less to extending the accepted length. For example, tokens $8$ and $12$ are removed in this stage. If the tree still exceeds the budget, WETAP further applies \emph{fallback pruning} by removing remaining leaf tokens with the lowest cumulative probabilities, such as tokens $15$ and $16$. 

The final pruned token tree is shown in the bottom-left part of Figure~\ref{fig:visualization}.

\section{F. Analysis of Entropy-Width Monotonicity}
\label{app:proof1}

This section provides the theoretical analysis for Proposition 1 in Section 4.1. The goal is to motivate the positive monotonic relationship between layer-wise entropy and the desired expansion width under a simplified coverage-cost model. The proof proceeds in three steps. We first justify the exponential approximation of sorted token probabilities (§ F.1). Based on this distribution, we show that entropy is inversely related to the probability decay rate (§ F.2). Finally, we show that the optimal width increases with entropy, providing theoretical motivation for Proposition 1 (§ F.3).

\subsection{F.1 Exponential Approximation of Token Probabilities}
\label{subsec:e1}

\noindent\textbf{Exponential rank-probability approximation.}
Let $z_1 \ge z_2 \ge \cdots \ge z_W$ denote the sorted logits of candidate tokens. 
We view these logits as samples from a smooth function $z(i)$ over token rank $i$. 
Under a local first-order approximation,
\begin{equation}
    z(i)
    \approx
    z(0) + z'(0)i.
\end{equation}
Since the logits are sorted in descending order, we have $z'(0)\leq 0$. 
Letting $a=z(0)$ and $\beta=-z'(0)\geq 0$, we obtain
\begin{equation}
    z_i
    \approx
    a-\beta i.
\end{equation}
Applying softmax yields
\begin{equation}
\begin{aligned}
    q'(x_i)
    &=
    \frac{\exp(z_i)}
    {\sum_{j=1}^{W}\exp(z_j)} \\
    &\approx
    \frac{\exp(a-\beta i)}
    {\sum_{j=1}^{W}\exp(a-\beta j)} \\
    &=
    C(\beta)\exp(-\beta i),
\end{aligned}
\end{equation}
where
\begin{equation}
    C(\beta)
    =
    \left(
    \sum_{j=1}^{W}\exp(-\beta j)
    \right)^{-1}
\end{equation}
is the normalization constant. 
Therefore, under the local linear approximation of sorted logits, the corresponding token probabilities approximately follow an exponential decay with respect to token rank.

\subsection{F.2 Relationship between Entropy and Probability Decay}
\label{subsec:e3}

\noindent\textbf{Relationship between entropy and decay rate for a finite token-rank exponential distribution.}
Consider the finite token-rank exponential distribution
\begin{equation}
\begin{aligned}
    q_i(\beta)
    &= C(\beta)\exp(-\beta i) \\
    &= \frac{\exp(-\beta i)}{Z(\beta)},
\end{aligned}
\end{equation}
where
\begin{equation}
    Z(\beta)=\sum_{j=1}^{W}\exp(-\beta j).
\end{equation}
For $\beta>0$, the entropy $H(\beta)$ is a strictly decreasing function of $\beta$. Equivalently, the decay rate $\beta$ decreases as entropy increases:
\begin{equation}
    \frac{\partial \beta}{\partial H}<0.
\end{equation}

\begin{proof}
The entropy of $q_i(\beta)$ is
\begin{equation}
    H(\beta)
    =
    -\sum_{i=1}^{W}q_i(\beta)\log q_i(\beta).
\end{equation}
Since
\begin{equation}
    \log q_i(\beta)
    =
    -\beta i-\log Z(\beta),
\end{equation}
we obtain
\begin{equation}
\begin{aligned}
    H(\beta)
    &=
    -\sum_{i=1}^{W}q_i(\beta)
    \left(-\beta i-\log Z(\beta)\right) \\
    &=
    \beta\mathbb{E}_{q_\beta}[i]+\log Z(\beta),
\end{aligned}
\end{equation}
where
\begin{equation}
    \mathbb{E}_{q_\beta}[i]
    =
    \sum_{i=1}^{W}i\,q_i(\beta)
\end{equation}
denotes the expected token rank under $q_i(\beta)$.

For this exponential distribution,
\begin{equation}
    \frac{\partial \log Z(\beta)}{\partial \beta}
    =
    -\mathbb{E}_{q_\beta}[i],
\end{equation}
and
\begin{equation}
    \frac{\partial \mathbb{E}_{q_\beta}[i]}{\partial \beta}
    =
    -\mathrm{Var}_{q_\beta}(i).
\end{equation}
Therefore,
\begin{equation}
\begin{aligned}
    \frac{\partial H}{\partial \beta}
    &=
    \mathbb{E}_{q_\beta}[i]
    +
    \beta
    \frac{\partial \mathbb{E}_{q_\beta}[i]}{\partial \beta}
    +
    \frac{\partial \log Z(\beta)}{\partial \beta} \\
    &=
    -\beta\mathrm{Var}_{q_\beta}(i).
\end{aligned}
\end{equation}
Since $\beta>0$ and $\mathrm{Var}_{q_\beta}(i)>0$ for a non-degenerate rank distribution,
\begin{equation}
    \frac{\partial H}{\partial \beta}<0.
\end{equation}
Hence,
\begin{equation}
    \frac{\partial \beta}{\partial H}<0.
\end{equation}
This result shows that higher entropy corresponds to a flatter token-rank distribution with a smaller decay rate.
\end{proof}

\subsection{F.3 Proof of Proposition 1}
\label{subsec:e4}

\noindent\textbf{Proposition 1
(Entropy-width monotonicity under a coverage-cost model).}
Under an exponential approximation of token probabilities and a simplified coverage-cost objective, the optimal expansion width $W_t^*$ increases monotonically with layer entropy:
\begin{equation}
    \frac{\partial W_t^*}{\partial H_t}>0.
\end{equation}

\begin{proof}
At layer $t$, we model the width decision as a simplified trade-off between
uncovered probability mass and expansion cost. Specifically, we define
\begin{equation}
    \mathcal{L}(W_t)
    =
    \left(
    1-\sum_{i=1}^{W_t}q'(x_i)
    \right)
    +
    \lambda W_t,
\end{equation}
where the first term measures the probability mass not covered by the
retained candidates, and $\lambda>0$ denotes the marginal cost of expanding
one additional branch.

Increasing the width from $W_t-1$ to $W_t$ changes the objective by
\begin{equation}
\begin{aligned}
    \Delta\mathcal{L}
    &=
    \mathcal{L}(W_t)-\mathcal{L}(W_t-1) \\
    &=
    -q'(x_{W_t})+\lambda.
\end{aligned}
\end{equation}
Hence, adding the $W_t$-th candidate is beneficial when
\begin{equation}
    q'(x_{W_t})>\lambda.
\end{equation}
The optimal boundary is therefore approximately characterized by
\begin{equation}
    q'(x_{W_t^*})\approx\lambda.
\end{equation}

Using the exponential rank-probability approximation
\begin{equation}
    q'(x_i)
    \approx
    C(\beta)\exp(-\beta i),
\end{equation}
the marginal condition becomes
\begin{equation}
    C(\beta(H_t))
    \exp\left(-\beta(H_t)W_t^*\right)
    \approx
    \lambda.
\end{equation}
Under a local approximation in which the variation of the normalization
term $C(\beta)$ is negligible relative to that of the exponential decay
term, solving for $W_t^*$ gives
\begin{equation}
    W_t^*
    \approx
    \frac{\log(C/\lambda)}{\beta(H_t)}.
\end{equation}
When $C>\lambda$, the numerator is positive. From the preceding entropy--decay analysis in Section F.2, higher entropy corresponds to a smaller decay rate:
\begin{equation}
    \frac{\partial\beta(H_t)}{\partial H_t}<0.
\end{equation}
Therefore,
\begin{equation}
\begin{aligned}
    \frac{\partial W_t^*}{\partial H_t}
    &\approx
    -
    \frac{\log(C/\lambda)}
    {\beta(H_t)^2}
    \frac{\partial\beta(H_t)}
    {\partial H_t} \\
    &>0.
\end{aligned}
\end{equation}
Thus, under the simplified coverage-cost model, a layer with higher entropy
is associated with a larger optimal expansion width. This result provides
theoretical motivation for the monotonic entropy-to-width mapping adopted
in WETAP.
\end{proof}

\section{G. Analysis of Expected-Length Gain for Probability-Depth Joint Pruning}
\label{app:proof2}

This section provides a theoretical motivation for probability-depth joint pruning in WETAP. The analysis proceeds in four steps. First, we decompose the expected accepted length as the sum of acceptance probabilities of retained tokens (§~G.1). Second, we show that sibling-dominated shallow tokens have limited marginal gain due to mutual exclusivity (§ G.2). Third, we show that structurally valid deeper tokens can still provide positive contribution when their conditional acceptance probabilities are non-zero (§ G.3). Finally, we derive a sufficient condition under which reallocating budget from low-gain shallow tokens to useful deeper tokens improves the expected accepted length (§ G.4).

\subsection{G.1 Expected Length Decomposition}
\label{subsec:f1}

\noindent\textbf{Expected accepted-length decomposition.}
Let $\mathcal{V}$ denote the set of retained non-root tokens in a valid draft token tree. 
For each token $v\in\mathcal{V}$, let $A_v$ denote the event that the verification path reaches and accepts $v$. 
Then, the expected number of accepted draft tokens is
\begin{equation}
    \mathbb{E}[L]
    =
    \sum_{v\in\mathcal{V}}\mathbb{P}(A_v).
\end{equation}

Suppose a set of retained tokens $\mathcal{U}\subseteq\mathcal{V}$ is replaced by another set $\mathcal{W}$, where the resulting tree remains valid, $|\mathcal{U}|=|\mathcal{W}|$, and the acceptance probabilities of all unaffected tokens remain unchanged. 
Then, the change in expected accepted length is
\begin{equation}
    \Delta\mathbb{E}[L]
    =
    \sum_{w\in\mathcal{W}}\mathbb{P}(A_w)
    -
    \sum_{u\in\mathcal{U}}\mathbb{P}(A_u).
\end{equation}
Therefore, the replacement increases the expected accepted length when
\begin{equation}
    \sum_{w\in\mathcal{W}}\mathbb{P}(A_w)
    >
    \sum_{u\in\mathcal{U}}\mathbb{P}(A_u).
\end{equation}

\begin{proof}
For each retained token $v\in\mathcal{V}$, define the indicator variable
\begin{equation}
    I_v=\mathbb{I}(A_v).
\end{equation}
Since the accepted tokens form a prefix of the realized verification path, the accepted length can be written as
\begin{equation}
    L
    =
    \sum_{v\in\mathcal{V}}I_v.
\end{equation}
By the linearity of expectation,
\begin{equation}
\begin{aligned}
    \mathbb{E}[L]
    &=
    \sum_{v\in\mathcal{V}}\mathbb{E}[I_v] \\
    &=
    \sum_{v\in\mathcal{V}}\mathbb{P}(A_v).
\end{aligned}
\end{equation}

Let the updated retained-token set be
\begin{equation}
    \mathcal{V}'
    =
    (\mathcal{V}\setminus\mathcal{U})\cup\mathcal{W}.
\end{equation}
Because the acceptance probabilities of all unaffected tokens remain unchanged, their contributions cancel when comparing the two trees. Therefore,
\begin{equation}
\begin{aligned}
    \Delta\mathbb{E}[L]
    &=
    \sum_{v\in\mathcal{V}'}\mathbb{P}(A_v)
    -
    \sum_{v\in\mathcal{V}}\mathbb{P}(A_v) \\
    &=
    \sum_{w\in\mathcal{W}}\mathbb{P}(A_w)
    -
    \sum_{u\in\mathcal{U}}\mathbb{P}(A_u).
\end{aligned}
\end{equation}
Hence, the replacement increases the expected accepted length whenever the total acceptance probability of the newly retained tokens exceeds that of the removed tokens.
\end{proof}

\subsection{G.2 Limited Marginal Gain of Sibling-Dominated Shallow Tokens}
\label{subsec:f2}

\noindent\textbf{Limited marginal gain of sibling-dominated shallow tokens.}
Let $u$ be a shallow token with parent $\mathrm{pa}(u)$, and let $\mathcal{S}_u$ denote a set of higher-probability siblings under the same parent. If these siblings cover all but a residual probability mass $\eta_u$ conditioned on the parent path being accepted, i.e.,
\begin{equation}
    1-
    \sum_{s\in\mathcal{S}_u}
    \mathbb{P}(A_s\mid A_{\mathrm{pa}(u)})
    \leq \eta_u,
\end{equation}
then
\begin{equation}
    \mathbb{P}(A_u)
    \leq
    \eta_u\mathbb{P}(A_{\mathrm{pa}(u)})
    \leq
    \eta_u.
\end{equation}

\begin{proof}
Tokens sharing the same parent are alternative candidates at the same position and are therefore mutually exclusive. If the higher-probability siblings in $\mathcal{S}_u$ already cover most of the conditional probability mass, the conditional acceptance probability of $u$ is bounded by the residual mass:
\begin{equation}
\begin{aligned}
    \mathbb{P}(A_u\mid A_{\mathrm{pa}(u)})
    &\leq
    1-
    \sum_{s\in\mathcal{S}_u}
    \mathbb{P}(A_s\mid A_{\mathrm{pa}(u)}) \\
    &\leq \eta_u.
\end{aligned}
\end{equation}
Using the chain rule,
\begin{equation}
\begin{aligned}
    \mathbb{P}(A_u)
    &=
    \mathbb{P}(A_u\mid A_{\mathrm{pa}(u)})
    \mathbb{P}(A_{\mathrm{pa}(u)}) \\
    &\leq
    \eta_u\mathbb{P}(A_{\mathrm{pa}(u)}) \\
    &\leq
    \eta_u.
\end{aligned}
\end{equation}
Thus, a shallow token whose higher-probability siblings already dominate the conditional distribution provides only limited marginal gain.
\end{proof}

\subsection{G.3 Positive Contribution of Deeper Candidates}
\label{subsec:f3}

\noindent\textbf{Positive gain of structurally valid deeper tokens.}
Let $w$ be a deeper candidate token retained in a structurally valid tree. If its parent path has non-zero acceptance probability and its conditional acceptance probability is $\delta_w>0$, i.e.,
\begin{equation}
\begin{aligned}
    \mathbb{P}(A_{\mathrm{pa}(w)}) &> 0, \\
    \mathbb{P}(A_w\mid A_{\mathrm{pa}(w)}) &= \delta_w>0,
\end{aligned}
\end{equation}
then
\begin{equation}
    \mathbb{P}(A_w)=\epsilon_w>0.
\end{equation}

\begin{proof}
Because the pruned tree is structurally valid, all ancestors of each retained token are also retained. Therefore, a deeper token $w$ can be accepted when its parent path is accepted and $w$ has a non-zero conditional acceptance probability. By the chain rule,
\begin{equation}
\begin{aligned}
    \mathbb{P}(A_w)
    &=
    \mathbb{P}(A_w\mid A_{\mathrm{pa}(w)})
    \mathbb{P}(A_{\mathrm{pa}(w)}) \\
    &=
    \delta_w\mathbb{P}(A_{\mathrm{pa}(w)}).
\end{aligned}
\end{equation}
Since both terms on the right-hand side are positive,
\begin{equation}
    \mathbb{P}(A_w)=\epsilon_w>0.
\end{equation}
Thus, a structurally valid deeper token provides a positive contribution to the expected accepted length whenever its parent path and conditional acceptance probability are both non-zero.
\end{proof}

\subsection{G.4 Proof of Proposition 2}
\label{subsec:f4}

\noindent\textbf{Proposition 2 
(Sufficient condition for expected-length gain).}
Under a fixed draft-token budget, let $\mathcal{V}_{\mathrm{prob}}$ denote the token set retained by probability-only pruning. Let $\mathcal{V}_{\mathrm{joint}}$ denote the token set obtained by replacing a subset of shallow tokens from $\mathcal{V}_{\mathrm{prob}}$, denoted as $\mathcal{U}_{\mathrm{shallow}} \subset \mathcal{V}_{\mathrm{prob}}$, with deeper tokens $\mathcal{W}_{\mathrm{deep}}$, where $|\mathcal{U}_{\mathrm{shallow}}|=|\mathcal{W}_{\mathrm{deep}}|$. If
\begin{equation}
    \sum_{w \in \mathcal{W}_{\mathrm{deep}}} \mathbb{P}(A_w)
    >
    \sum_{u \in \mathcal{U}_{\mathrm{shallow}}} \mathbb{P}(A_u),
\end{equation}
then this replacement yields a higher expected accepted length:
\begin{equation}
    \mathbb{E}[L]_{\mathcal{V}_{\mathrm{joint}}}
    -
    \mathbb{E}[L]_{\mathcal{V}_{\mathrm{prob}}}
    >
    0.
\end{equation}

\begin{proof}
From Section G.1, the expected accepted length of a retained token set is the sum of the acceptance probabilities of its retained tokens. 
Therefore, the expected-length difference between $\mathcal{V}_{\mathrm{joint}}$ and $\mathcal{V}_{\mathrm{prob}}$ is
\begin{equation}
\label{eq:expected_diff}
\begin{aligned}
    \Delta \mathbb{E}[L]
    &=
    \mathbb{E}[L]_{\mathcal{V}_{\mathrm{joint}}}
    -
    \mathbb{E}[L]_{\mathcal{V}_{\mathrm{prob}}} \\
    &=
    \sum_{w \in \mathcal{W}_{\mathrm{deep}}}
    \mathbb{P}(A_w)
    -
    \sum_{u \in \mathcal{U}_{\mathrm{shallow}}}
    \mathbb{P}(A_u).
\end{aligned}
\end{equation}

For shallow tokens in $\mathcal{U}_{\mathrm{shallow}}$, Section G.2 shows that their marginal gain can be limited when higher-probability siblings dominate the conditional distribution. 
Thus, for each $u \in \mathcal{U}_{\mathrm{shallow}}$, we have
\begin{equation}
\label{eq:shallow_bound}
    \mathbb{P}(A_u) \le \eta_u.
\end{equation} 

In contrast, even as cumulative draft probability decreases with depth, some deeper candidates can still retain non-negligible acceptance probabilities. For each structurally valid deep token $w \in \mathcal{W}_{\mathrm{deep}}$, Section G.3 gives
\begin{equation}
\label{eq:deep_bound}
    \mathbb{P}(A_w)=\epsilon_w>0.
\end{equation}

Applying the bounds in Eqs.~\eqref{eq:shallow_bound} and~\eqref{eq:deep_bound} to Eq.~\eqref{eq:expected_diff}, we obtain
\begin{equation}
\label{eq:expected_diff_bound}
\begin{aligned}
    \Delta \mathbb{E}[L]
    &=
    \sum_{w \in \mathcal{W}_{\mathrm{deep}}}
    \mathbb{P}(A_w)
    -
    \sum_{u \in \mathcal{U}_{\mathrm{shallow}}}
    \mathbb{P}(A_u) \\
    &\ge
    \sum_{w \in \mathcal{W}_{\mathrm{deep}}} \epsilon_w
    -
    \sum_{u \in \mathcal{U}_{\mathrm{shallow}}} \eta_u.
\end{aligned}
\end{equation}

When the total contribution of the selected deeper tokens exceeds the marginal contribution of the removed shallow tokens, i.e.,
\begin{equation}
    \sum_{w \in \mathcal{W}_{\mathrm{deep}}} \epsilon_w
    >
    \sum_{u \in \mathcal{U}_{\mathrm{shallow}}} \eta_u,
\end{equation}
we obtain
\begin{equation}
    \Delta \mathbb{E}[L]>0.
\end{equation}

This condition is consistent with the depth-dependent behavior observed in Section 3.3: shallow lower-ranked tokens often have limited marginal gain due to mutual exclusivity, while some deeper tokens still retain non-negligible acceptance potential. 
Therefore, reallocating budget from low-gain shallow tokens to useful deeper tokens can improve the expected accepted length, motivating the incorporation of depth as an empirically effective heuristic in the pruning score.
\end{proof}

\end{document}